%% file: main.tex
\documentclass[10pt,twocolumn,letterpaper]{article}

\usepackage[pagenumbers]{cvpr} % To force page numbers, e.g. for an arXiv version

\usepackage{multirow}

\definecolor{cvprblue}{rgb}{0.21,0.49,0.74}
\usepackage[pagebackref,breaklinks,colorlinks,allcolors=cvprblue]{hyperref}
\makeatletter
\renewcommand{\paragraph}{%
  \@startsection{paragraph}{4}%
  {\z@}{0.5em}{-0.5em}%
  {\normalfont\normalsize\bfseries}%
}
\makeatother

\def\confName{CVPR}
\def\confYear{2027}

\addtocontents{toc}{\protect\setcounter{tocdepth}{-1}}

\usepackage{algorithm}
\usepackage{algpseudocode}

\title{How Editable Is OOD Generalization? Exploring Beyond Trained Weights}

\author{
Yue Zhang$^{1}$ \quad
Weijie Tu$^{2}$ \quad
Jiaxuan Liu$^{3}$ \quad
Weijian Deng$^{3}$ \quad
Hehe Fan$^{1,}$\thanks{Corresponding author.} \\[0.5em]
{\normalsize
$^{1}$Zhejiang University \quad
$^{2}$Australian National University \quad
$^{3}$Tsinghua University
}
}

\begin{document}
\maketitle
\input{sec/0_abstract}    
\input{sec/1_intro}
\input{sec/2_related_work}

\input{sec/3_method}

\input{sec/5_conclusion}

% \newpage
{\small
\bibliographystyle{ieeenat_fullname}
\bibliography{main}
}

\input{sec/X_suppl}

\end{document}

%% file: sec/0_abstract.tex
\begin{abstract}
The generalization of a neural network is typically assessed using the weights obtained through training. Yet a single trained solution may reveal only part of the out-of-distribution (OOD) behavior accessible nearby in weight space. How much can OOD performance vary while the model's in-distribution (ID) outputs remain approximately unchanged? We investigate this question across visual classifiers and distribution shifts using target-label-guided searches that approximately match the original model's logits on a fixed ID probe set. Small relative weight displacements yield both higher and lower OOD accuracies, despite limited changes in the evaluated ID outputs. The searches exhibit repeatable displacement directions across steps and random seeds, and reversing a displacement can reverse its effect on target accuracy. Higher OOD accuracy persists under small random weight perturbations, extending favorable outcomes beyond a single selected configuration. Interpolating between lower- and higher-accuracy weights also produces a gradual change in OOD accuracy while ID outputs remain approximately unchanged. However, weight changes that improve accuracy on one distribution often provide little benefit on another. Together, these findings reveal that nearby weights with approximately matching ID outputs can exhibit different OOD behavior.
\end{abstract}

%% file: sec/1_intro.tex
\section{Introduction}
\label{sec:intro}

The generalization of a neural network is typically assessed using the weights obtained through training. 
% This assessment concerns performance on unseen data, both from the training distribution and under distribution shift. 
Of particular interest is out-of-distribution (OOD) generalization: deep neural networks can achieve strong in-distribution (ID) accuracy yet deteriorate when the test distribution changes~\cite{hendrycks2019benchmarking}. This gap motivates work on improving OOD performance through training data, objectives, and adaptation procedures~\cite{hendrycks2020augmix,hendrycks2019pretraining,madry2018towards,wortsman2022robust,deng2022invariance,tu2025holistic}. Evaluating the trained weights, however, reveals only one solution's response to distribution shift. How much of that response is determined by its ID behavior, and how much can change without materially altering its ID outputs?

\begin{figure}[t!]
    \centering
    \includegraphics[width=1.0\linewidth]{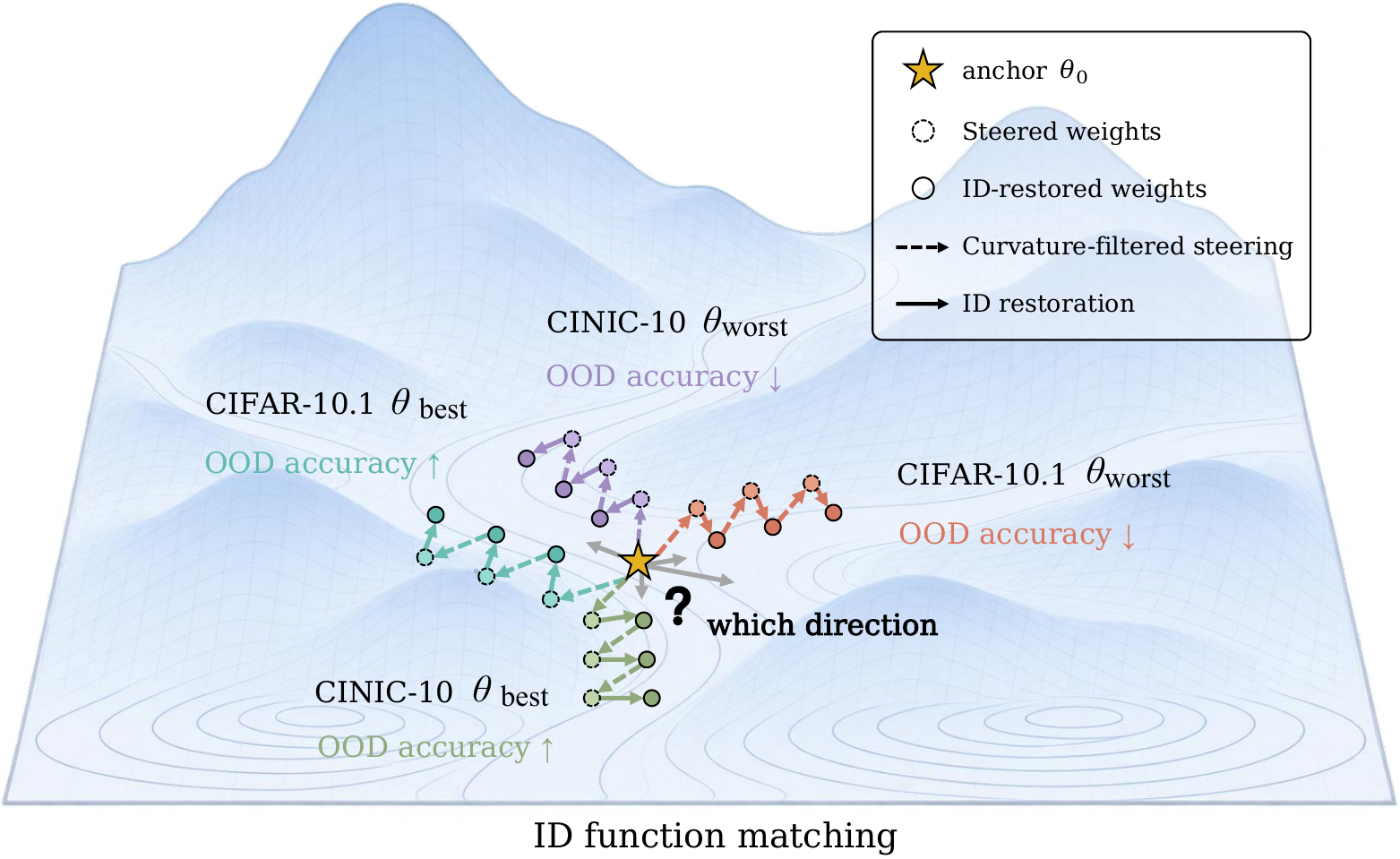}
    \caption{\textbf{Different OOD outcomes under approximately matched ID outputs.}
Starting from the same trained anchor $\boldsymbol{\theta}_0$, target-guided searches reach weights with higher and lower OOD accuracy while approximately preserving its logits on the ID probe set.
Hessian Null Space Continuation (HNC) provides the exploration tool, combining curvature-filtered steering with ID restoration.
The trajectories for CIFAR-10.1 and CINIC-10 illustrate how the direction of OOD change depends on the target distribution.}
    \label{fig:teaser}
\end{figure}

Studies of weight space provide reasons to look beyond a single trained solution. Mode connectivity shows that distinct networks can be connected by low-loss paths~\cite{draxler2018essentially,garipov2018loss}, with extensions involving parameter symmetries and Transformers~\cite{zhao2025symmetry,theus2025generalized}. Weight averaging and task arithmetic demonstrate that modifying weights can alter accuracy, robustness, and task behavior~\cite{wortsman2022soups,wortsman2022robust,ilharco2023arithmetic}, while Neural Thickets examines task-specific experts around pretrained weights~\cite{gan2026thickets}. These findings motivate examining alternative weights, but leave open what OOD variation remains when changes to one trained model's ID outputs are explicitly restricted.
This restriction goes beyond maintaining ID accuracy. Two models can attain the same accuracy while making errors on different examples, or retain the same predicted classes while assigning different logits. Underspecification shows that comparable ID performance can coexist with different deployment behavior~\cite{damour2022underspecification}. We ask a more constrained question: \emph{how much can OOD performance change when we modify a trained model's weights while approximately preserving its ID outputs?} Matching the anchor's logits on a fixed ID probe set controls changes in individual outputs, allowing us to examine OOD variation under a stronger constraint than accuracy preservation alone.

We investigate this question through controlled weight exploration (Figure~\ref{fig:teaser}). Starting from a fixed trained model, we use an ID function-matching loss to penalize logit differences on the probe set. Hessian Null Space Continuation (HNC)~\cite{huang2026hnc} provides the exploration tool, combining curvature-filtered steering with ID restoration. Separate searches decrease or increase target cross-entropy to reveal favorable and unfavorable OOD outcomes. Target labels provide diagnostic guidance: the endpoints describe outcomes found on the labeled search set, rather than global extrema or held-out estimates of improvement.

Across architectures and shifts, small relative weight displacements lead to both higher and lower OOD accuracies while ID outputs remain approximately unchanged. The associated displacements follow similar orientations across search steps and random seeds for a fixed target distribution and objective, while favorable and unfavorable searches are negatively aligned. Reversing a displacement can reverse its effect on target accuracy, although some reflected weights exceed the original ID logit-MSE threshold. These observations reveal repeatable directions of OOD change.

We also examine model behavior around and between the selected weights. 
Small random perturbations around favorable endpoints preserve their OOD accuracy and, at smaller radii, maintain ID output agreement. 
Interpolating between unfavorable and favorable endpoints produces a gradual change in OOD accuracy while approximately preserving ID outputs at the sampled points.

This directional structure is target-dependent. Comparisons in the full parameter space reveal different directions across targets, and gains on one shift often provide little benefit on another. Transfer, where observed, can also be asymmetric. Our study therefore characterizes both the variation accessible under matched ID outputs and its dependence on the target distribution. Identifying favorable directions without target labels remains an open question.

Our main contributions are:
\begin{itemize}
\item We characterize OOD accuracy variation across architectures and shifts under small weight displacements that approximately preserve ID probe outputs.
\item We examine directional consistency, reversal, local perturbations, and interpolation, then assess how directions and accuracy gains vary across distributions.
\end{itemize}

%% file: sec/2_related_work.tex
\section{Related Work}
\label{sec:related}

\begin{figure*}[t]
    \centering
    \includegraphics[width=1.0\linewidth]{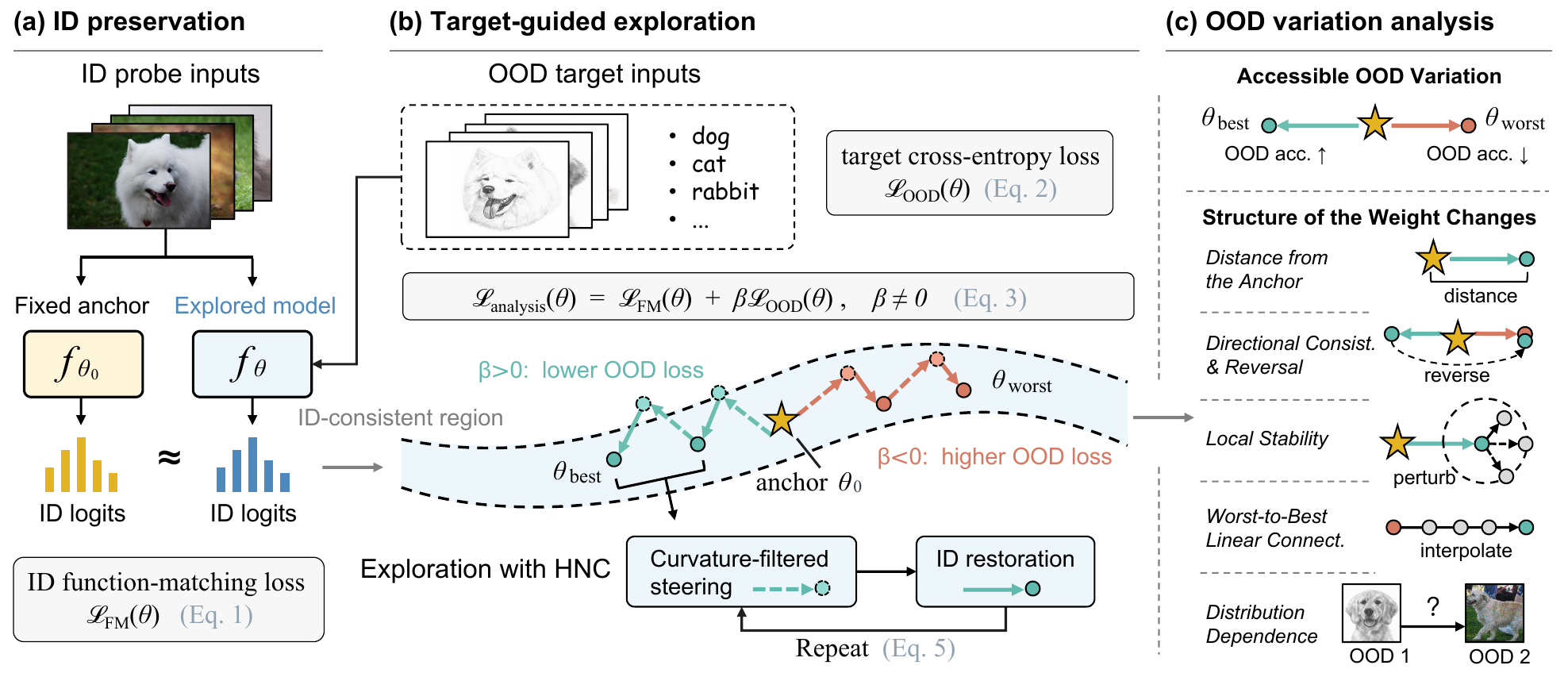}
    \caption{\textbf{Analysis framework for OOD variation under approximately preserved ID outputs.}
(a) ID function matching penalizes differences between the explored model's logits and those of a trained anchor on the ID probe set.
(b) Target cross-entropy guides separate searches toward lower ($\beta>0$) and higher ($\beta<0$) OOD loss.
Hessian Null Space Continuation (HNC) alternates curvature-filtered steering with ID restoration to limit output drift.
(c) The resulting configurations reveal the OOD accuracy range found by the searches and support analyses of displacement magnitude, directional consistency and reversal, local stability, linear connectivity, and distribution dependence.
Target labels provide diagnostic guidance; the best and worst configurations are search outcomes rather than global extrema.}
    \label{fig:pipeline}
\end{figure*}

\textbf{Mode connectivity and function preservation.}
Mode-connectivity studies show that trained solutions are linked by continuous low-loss paths~\cite{garipov2018loss,draxler2018essentially,tahir2020numerical}. 
Mechanistic Mode Connectivity~\cite{lubana2023mechanistic} relates linear connectivity to shared invariances and studies targeted changes to predictive mechanisms. 
Other work examines parameter symmetries~\cite{ainsworth2023git,zhao2025symmetry}, and connections via low-loss surfaces~\cite{ren2025bezier}. 
Recent work also studies linear connectivity between independently trained Transformers after alignment~\cite{theus2025generalized}.
Orthogonal Gradient Descent~\cite{farajtabar2020orthogonal} is closer to this output-preservation perspective: it projects new-task gradients to limit changes in previous-task outputs and reduce forgetting. 
This distinguishes output agreement from low aggregate task loss. 
Our question concerns the OOD performance range and displacement geometry compatible with approximately preserved ID outputs. 
HNC~\cite{huang2026hnc} enables approximately function-preserving traversal via curvature-filtered steering and output restoration to study representational and mechanistic diversity, including differences on OOD probes.
We use HNC to analyze the structure of OOD performance variation across classifier architectures and shifts.
We relate displacement, directional consistency, and reversal to OOD performance and track ID and OOD behavior between the favorable and unfavorable weights.

\paragraph{Weight-space modification and nearby experts.}
Model Soups improves performance by averaging fine-tuned weights~\cite{wortsman2022soups}, while WiSE-FT interpolates pretrained and fine-tuned weights to balance target accuracy and robustness under shift~\cite{wortsman2022robust}.
Task arithmetic demonstrates that adding or negating task-associated weight displacements can steer model behavior~\cite{ilharco2023arithmetic}.
Neural Thickets investigates task experts around pretrained weights through perturbation, selection, and voting~\cite{gan2026thickets}; reanalysis examines the contributions of selection, sampling, and held-out evaluation to these gains~\cite{asilis2026revisiting}.
These studies motivate our examination of weight displacements and their direction, including whether reversing a harmful displacement can improve OOD accuracy. Our setting requires approximate agreement with an anchor's ID outputs, and evaluates favorable and unfavorable configurations to characterize the OOD performance range. This constraint helps isolate OOD variation under similar ID behavior. We use target-label-guided exploration, then examine consistency across steps and seeds and transfer across shifts to distinguish target-specific structure from improvements.

\paragraph{Model editing and weight-space programming.}
Model editing modifies selected behavior while seeking to preserve unrelated outputs. MEND learns gradient transformations for targeted edits~\cite{mitchell2022mend}, while ROME and MEMIT directly update factual associations through weight changes~\cite{meng2022rome,meng2023memit}. AlphaEdit constrains updates using a null space associated with preserved knowledge to reduce interference~\cite{fang2025alphaedit}. Recent weight-space programming experiments further demonstrate GPT-6 Astra inspecting and modifying network weights without gradient-based training~\cite{takehi2026weightspace}. These approaches establish ways to change model behavior after training. We examine the behavioral freedom that remains when a trained classifier's ID probe logits are approximately preserved: how much OOD accuracy can change, how the associated weight displacements are structured, and whether their effects extend across distributions.

%% file: sec/3_method.tex
\section{Generalization Beyond the Trained Weights}
\label{sec:analysis}
\label{sec:method}
\label{sec:experiments}

We study how OOD generalization changes when a trained model's weights are modified while its ID outputs remain approximately unchanged. Figure~\ref{fig:pipeline} summarizes our analysis framework: ID function matching constrains output drift, while target-label-guided exploration probes different OOD outcomes. We first characterize the performance range found by these searches, then examine the magnitude, direction, and geometry of the associated weight changes.

\subsection{Analysis Framework}
\label{sec:preliminaries}

Let $\mathbf{f}_{\boldsymbol{\theta}}:\mathcal{X}\rightarrow\mathbb{R}^C$ denote a classifier with parameters $\boldsymbol{\theta}$ and $C$ output logits. The trained weights $\boldsymbol{\theta}_0$ serve as the \emph{anchor}. 
We use a labeled ID probe set $\mathcal{D}_{\mathrm{ID}}=\{(\mathbf{x}_i,y_i)\}_{i=1}^{n}$ and a target dataset $\mathcal{D}_{\mathrm{OOD}}=\{(\mathbf{x}'_j,y'_j)\}_{j=1}^{m}$ drawn from a shifted distribution. 
Our goal is to characterize OOD performance variation across alternative weights that approximately preserve the anchor's ID outputs. Preserving ID accuracy alone is insufficient for this purpose: models with the same accuracy can make different predictions. We therefore match the anchor's logits on the ID probe set and use target labels to explore different OOD outcomes under this constraint.

\paragraph{Measuring ID preservation.}
We quantify output drift with the ID function-matching loss:
\begin{equation}
\mathcal{L}_{\mathrm{FM}}(\boldsymbol{\theta})
=\frac{1}{nC}\sum_{i=1}^{n}
\left\|\mathbf{f}_{\boldsymbol{\theta}}(\mathbf{x}_i)-\mathbf{f}_{\boldsymbol{\theta}_0}(\mathbf{x}_i)\right\|_2^2.
\label{eq:fm}
\end{equation}
Minimizing this loss encourages agreement with the anchor's logits. It uses only the ID inputs; their labels allow us to additionally measure classification accuracy. We report logit MSE, accuracy, and prediction agreement together, since a small average output discrepancy does not by itself establish unchanged predictions on every example.
We evaluate preservation and accuracy on the probe set.

\paragraph{Target-guided exploration.}
To probe the range of OOD outcomes, we run separate searches that decrease or increase target cross-entropy while matching ID outputs. Target labels provide diagnostic guidance for exploring these two directions. We define the target loss as follows:
\begin{equation}
\mathcal{L}_{\mathrm{OOD}}(\boldsymbol{\theta})
=\frac{1}{m}\sum_{j=1}^{m}
\ell_{\mathrm{CE}}\!\left(
\mathbf{f}_{\boldsymbol{\theta}}(\mathbf{x}'_j),y'_j\right).
\label{eq:target_ce}
\end{equation}
We express target steering and ID output matching through the following joint analysis objective:
\begin{equation}
\mathcal{L}_{\mathrm{analysis}}(\boldsymbol{\theta})
=\mathcal{L}_{\mathrm{FM}}(\boldsymbol{\theta})
+\beta\mathcal{L}_{\mathrm{OOD}}(\boldsymbol{\theta}),
\qquad \beta\ne 0.
\label{eq:analysis_loss}
\end{equation}
Positive $\beta$ guides exploration toward lower OOD loss, while negative $\beta$ guides it toward higher OOD loss. The magnitude $|\beta|$ controls the relative weight of the OOD term. In both cases, the function-matching term penalizes ID output drift. This expression summarizes the goals of exploration.

\paragraph{Exploration with HNC.}
An unconstrained update of the OOD loss can also change the anchor's ID outputs, making it difficult to isolate OOD variation under preserved ID behavior. We use HNC~\cite{huang2026hnc} because it favors directions in which the ID function-matching loss changes little. Its curvature filter suppresses components of the OOD gradient along directions with high ID curvature, while retaining components along flatter directions. Subsequent restoration steps reduce the remaining ID output drift. This allows us to explore different OOD outcomes while limiting changes to the anchor's ID predictions.
At weights $\boldsymbol{\theta}_t\in\mathbb{R}^{P}$, let $\mathbf{H}_t=\nabla_{\boldsymbol{\theta}}^2\mathcal{L}_{\mathrm{FM}}(\boldsymbol{\theta}_t)\in\mathbb{R}^{P\times P}$ denote the local Hessian. 
Following HNC~\cite{huang2026hnc}, we use the Gauss--Newton approximation $\mathbf{G}_t$ of $\mathbf{H}_t$ to obtain a positive semidefinite curvature operator.
HNC filters the OOD gradient, with the sign of $\beta$ determining the direction of exploration:
\begin{equation}
\mathbf{d}_t
= -\beta\left(\mathbf{I}+\mathbf{G}_t/\mu\right)^{-1}
\nabla_{\boldsymbol{\theta}}\mathcal{L}_{\mathrm{OOD}}(\boldsymbol{\theta}_t),
\label{eq:hnc_steering}
\end{equation}
where $\mathbf{I}$ is the identity matrix and $\mu>0$ controls damping. The filter rescales a gradient component along an eigenvector of $\mathbf{G}_t$ with eigenvalue $\lambda$ by $1/(1+\lambda/\mu)$, retaining components along nearly flat directions while attenuating those along sharp directions. 
We compute this direction using matrix-free conjugate gradients.

The filtered step is followed by ID function restoration:
\begin{equation}
\begin{aligned}
\widetilde{\boldsymbol{\theta}}_t
&=\boldsymbol{\theta}_t+\eta\mathbf{d}_t,\\
\boldsymbol{\theta}_{t+1}
&=\mathcal{R}_{\alpha}^{R}(\widetilde{\boldsymbol{\theta}}_t).
\end{aligned}
\label{eq:hnc_update}
\end{equation}
Here, $\mathcal{R}_{\alpha}(\boldsymbol{\theta})=\boldsymbol{\theta}-\alpha\nabla_{\boldsymbol{\theta}}\mathcal{L}_{\mathrm{FM}}(\boldsymbol{\theta})$ is one restoration step, and $\mathcal{R}_{\alpha}^{R}$ denotes $R$ successive applications. The step sizes $\eta$ and $\alpha$ control steering and restoration, respectively. Steering pursues the chosen target objective, restoration reduces the resulting ID drift, and relinearization updates the curvature as the weights move. We assess the achieved ID preservation directly throughout the search.

\subsection{How Much Can OOD Performance Vary?}
\label{sec:variability}
\paragraph{Experimental setting.}
We conduct our analysis in two settings based on CIFAR-10 and ImageNet-1K, covering different distribution shifts.
\underline{(i) CIFAR-10 setup.} We evaluate ResNet-50~\cite{he2016deep} and DenseNet-121~\cite{huang2017densely}. The CIFAR-10 test set~\cite{krizhevsky2009learning} serves as the ID dataset, while CIFAR-10.1~\cite{recht2018cifar}, CIFAR-10.2~\cite{lu2020harder}, the ImageNet portion of CINIC-10~\cite{darlow2018cinic}, and the Gaussian-S3 subset of CIFAR-10-C~\cite{hendrycks2019benchmarking} serve as the OOD datasets.
\noindent\underline{(ii) ImageNet-1K setup.} We evaluate ViT-Small~\cite{dosovitskiy2021image} and ResNet-50~\cite{he2016deep}. The ImageNet-1K validation set~\cite{deng2009imagenet} serves as the ID dataset, while ImageNet-V2~\cite{recht2019imagenet} and ImageNet-Sketch~\cite{wang2019global} serve as the OOD datasets. For each model and OOD dataset, we apply the exploration procedure in \S\,\ref{sec:preliminaries} from the same fixed anchor, with separate searches for lower and higher target loss.

\begin{table*}[t]
\centering
\caption{\textbf{OOD accuracy variation under approximately preserved ID outputs.} We compare the trained anchor $\boldsymbol{\theta}_0$ with configurations selected by searches for lower ($\beta>0$) and higher ($\beta<0$) target cross-entropy. ID and OOD accuracies are percentages. For the selected weights, ID logit MSE $\mathcal{L}_{\mathrm{FM}}$ is reported in units of $10^{-4}$ and relative weight displacement $\rho$ in units of $10^{-3}$. The endpoints exhibit different OOD accuracies despite small displacements and limited ID logit drift; target accuracy is measured on the labeled search set.}
\label{tab:ood_variation}
\small
\setlength{\tabcolsep}{2pt}
\renewcommand{\arraystretch}{1.12}
\begin{tabular*}{\textwidth}{@{\extracolsep{\fill}}llcc@{\hspace{5pt}}cccc@{\hspace{5pt}}cccc@{}}
\toprule
 & & \multicolumn{2}{c}{\textbf{Original} ($\boldsymbol{\theta}_0$)} & \multicolumn{4}{c}{\textbf{Lower OOD loss} ($\beta>0$)} & \multicolumn{4}{c}{\textbf{Higher OOD loss} ($\beta<0$)} \\
\cmidrule(lr){3-4}\cmidrule(lr){5-8}\cmidrule(l){9-12}
Network & OOD target & ID & OOD & $\mathcal{L}_{\mathrm{FM}}$ & ID & OOD & $\rho$ & $\mathcal{L}_{\mathrm{FM}}$ & ID & OOD & $\rho$ \\
\midrule
\multicolumn{12}{@{}l}{\textbf{(a) CIFAR-10} \quad \textit{ID: CIFAR-10 test set}} \\
\addlinespace[2.5pt]
 \multirow{4}{*}{\textbf{ResNet-50}} & CIFAR-10.1 & 93.65 & 85.95 & 8.98 & 93.65 & 97.25 & 9.33 & 9.45 & 93.60 & 79.35 & 7.75 \\
 & CIFAR-10.2 & 93.65 & 82.00 & 8.29 & 93.65 & 92.80 & 8.47 & 9.37 & 93.62 & 75.70 & 7.37 \\
 & CINIC-10 & 93.65 & 68.82 & 9.18 & 93.62 & 71.47 & 6.58 & 9.42 & 93.63 & 65.86 & 4.63 \\
 & Gaussian-S3 & 93.65 & 50.92 & 9.38 & 93.67 & 79.49 & 6.89 & 9.46 & 93.67 & 13.71 & 6.14 \\
\addlinespace[5pt]
\multirow{4}{*}{\textbf{DenseNet-121}} & CIFAR-10.1 & 94.06 & 86.80 & 9.48 & 94.08 & 95.75 & 7.12 & 8.97 & 94.02 & 81.60 & 5.74 \\
 & CIFAR-10.2 & 94.06 & 80.80 & 9.42 & 94.07 & 90.85 & 6.57 & 8.72 & 93.97 & 77.00 & 5.67 \\
 & CINIC-10 & 94.06 & 69.41 & 9.07 & 94.13 & 71.35 & 4.33 & 8.96 & 93.99 & 67.00 & 3.74 \\
 & Gaussian-S3 & 94.06 & 46.10 & 8.58 & 94.07 & 77.14 & 4.87 & 9.57 & 94.04 & 16.65 & 4.65 \\
\addlinespace[3pt]
\midrule
\multicolumn{12}{@{}l}{\textbf{(b) ImageNet-1K} \quad \textit{ID: ImageNet-1K validation set}} \\
\addlinespace[2.5pt]
 \multirow{2}{*}{\textbf{ViT-Small}} & ImageNet-V2 & 81.38 & 77.95 & 9.40 & 81.51 & 83.86 & 0.82 & 9.63 & 81.21 & 73.16 & 0.82 \\
 & ImageNet-Sketch & 81.38 & 32.90 & 9.32 & 81.41 & 46.10 & 0.66 & 9.63 & 81.37 & 17.75 & 0.65 \\
\addlinespace[5pt]
\multirow{2}{*}{\textbf{ResNet-50}} & ImageNet-V2 & 76.15 & 72.31 & 9.52 & 76.17 & 74.37 & 0.97 & 9.78 & 76.04 & 70.32 & 0.95 \\
 & ImageNet-Sketch & 76.15 & 24.09 & 9.38 & 76.13 & 28.15 & 0.63 & 9.11 & 76.13 & 20.34 & 0.65 \\
\bottomrule
\end{tabular*}
% \vspace{3pt}
\begin{minipage}{\textwidth}
\footnotesize
\end{minipage}
% \vspace{-0.3em}
\end{table*}

\paragraph{Accessible OOD variation.}
Table~\ref{tab:ood_variation} reports the original weights' ID and OOD accuracies alongside ID function-matching loss, ID accuracy, OOD accuracy, and relative weight displacement for both steering directions in the CIFAR-10 and ImageNet-1K setups. Reporting these metrics together allows us to assess OOD variation alongside the achieved preservation of ID behavior.
We compare the anchor $\boldsymbol{\theta}_0$ with the weights yielding the lowest and highest OOD losses found during the guided searches, denoted by $\boldsymbol{\theta}_{\mathrm{best}}$ and $\boldsymbol{\theta}_{\mathrm{worst}}$, respectively.
These endpoints describe the outcomes found by target-guided exploration and do not establish globally optimal or worst-performing weights.
The searches reveal substantial OOD variation while retaining approximate ID agreement across different architectures and dataset settings.
For ResNet-50 on Gaussian-S3, the $\boldsymbol{\theta}_{\mathrm{best}}$ and $\boldsymbol{\theta}_{\mathrm{worst}}$ endpoints change OOD accuracy by $+28.57$ and $-37.21$ relative to the anchor, while both change ID accuracy by only $+0.02$.
On ImageNet-Sketch, ViT-Small exhibits OOD accuracy changes of $+13.20$ and $-15.15$ at the corresponding endpoints, while ID accuracy changes by only $+0.03$ and $-0.01$, respectively.
Together, these results show that OOD accuracy can change substantially despite limited ID output drift, with the extent of change varying across target distributions.

\section{Structure of the Weight Changes}
\label{sec:structure}
The performance range establishes that different OOD outcomes are accessible. We next ask how the associated weights relate to the anchor and to one another. Our analysis proceeds from displacement magnitude (\S\,\ref{sec:distance}) to directional consistency and reversal (\S\,\ref{sec:direction}), then examines local stability (\S\,\ref{sec:stability}), linear interpolation between endpoints (\S\,\ref{sec:connectivity}), and cross-target transfer (\S\,\ref{sec:distribution}).

\subsection{Distance from the Anchor}\label{sec:distance}
The preceding results show that OOD accuracy can change while ID predictions remain similar. 
They do not establish whether small changes to the trained weights are sufficient to produce this variation. 
HNC preserves ID outputs approximately, but places no explicit bound on displacement from the anchor; its updates can accumulate over the search. 
We therefore define $\Delta\boldsymbol{\theta}_t=\boldsymbol{\theta}_t-\boldsymbol{\theta}_0$ and measure $\rho_t=\|\Delta\boldsymbol{\theta}_t\|_2/\|\boldsymbol{\theta}_0\|_2$ alongside ID drift and OOD accuracy. 
Table~\ref{tab:ood_variation} reports this displacement at the selected endpoints for both steering directions. 
For DenseNet-121 on Gaussian-S3, $\boldsymbol{\theta}_{\mathrm{best}}$ and $\boldsymbol{\theta}_{\mathrm{worst}}$ lie at relative distances of $4.87\times10^{-3}$ and $4.65\times10^{-3}$ from the anchor, respectively, yet their OOD accuracies differ by $60.49$ percentage points.
For ViT-Small on ImageNet-V2, the corresponding relative displacements are $8.2\times10^{-4}$ and $8.2\times10^{-4}$, with an OOD accuracy gap of $10.70$ percentage points.
Across all evaluated models and targets, endpoints satisfy $\rho<10^{-2}$ in the CIFAR-10 setting and $\rho<10^{-3}$ in the ImageNet-1K setting.
These results show that different generalization behaviors are accessible close to the trained solution, without requiring large movements in weight space.

\begin{figure*}[t]
    \centering
    \includegraphics[width=1.0\linewidth]{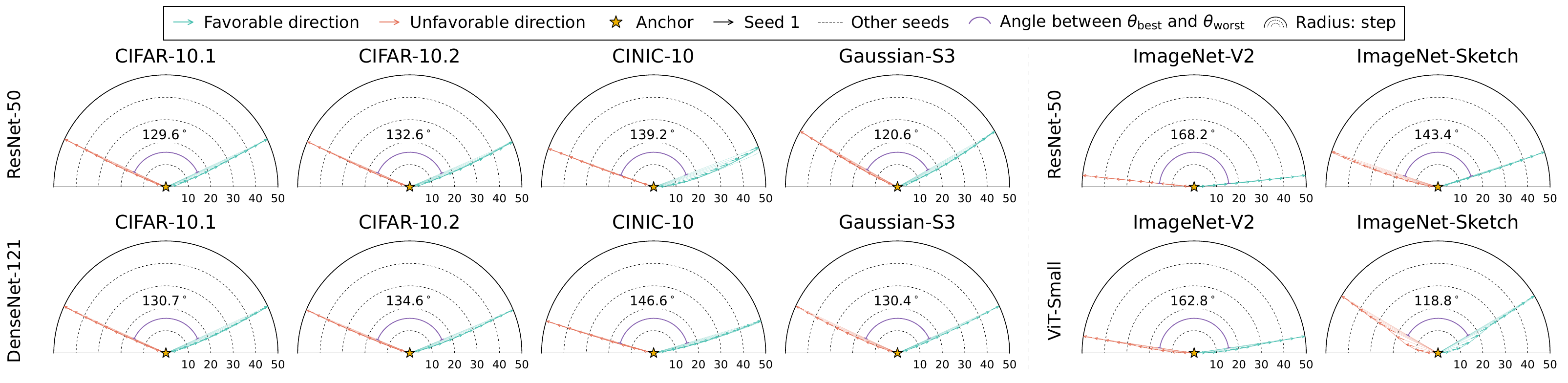}
    \caption{\textbf{Directional separation and consistency across steps and seeds.} We compare unit-normalized, anchor-relative displacements using cosine similarity. Panels cover ResNet-50 and DenseNet-121 in the CIFAR-10 setting, and ResNet-50 and ViT-Small in the ImageNet-1K setting. Colors distinguish favorable and unfavorable searches; solid and dotted lines distinguish random seeds. Radius denotes the search step, and annotations report the angle between favorable and unfavorable endpoint displacements. Angles above $90^\circ$ indicate negative alignment between the two branches, while similar orientations within each branch show consistency across steps and seeds. These comparisons concern accumulated displacements from the anchor, rather than individual updates.}
    \label{fig:best-worst-direction}
\end{figure*}

\begin{figure*}[t]
    \centering
    \includegraphics[width=1.0\linewidth]{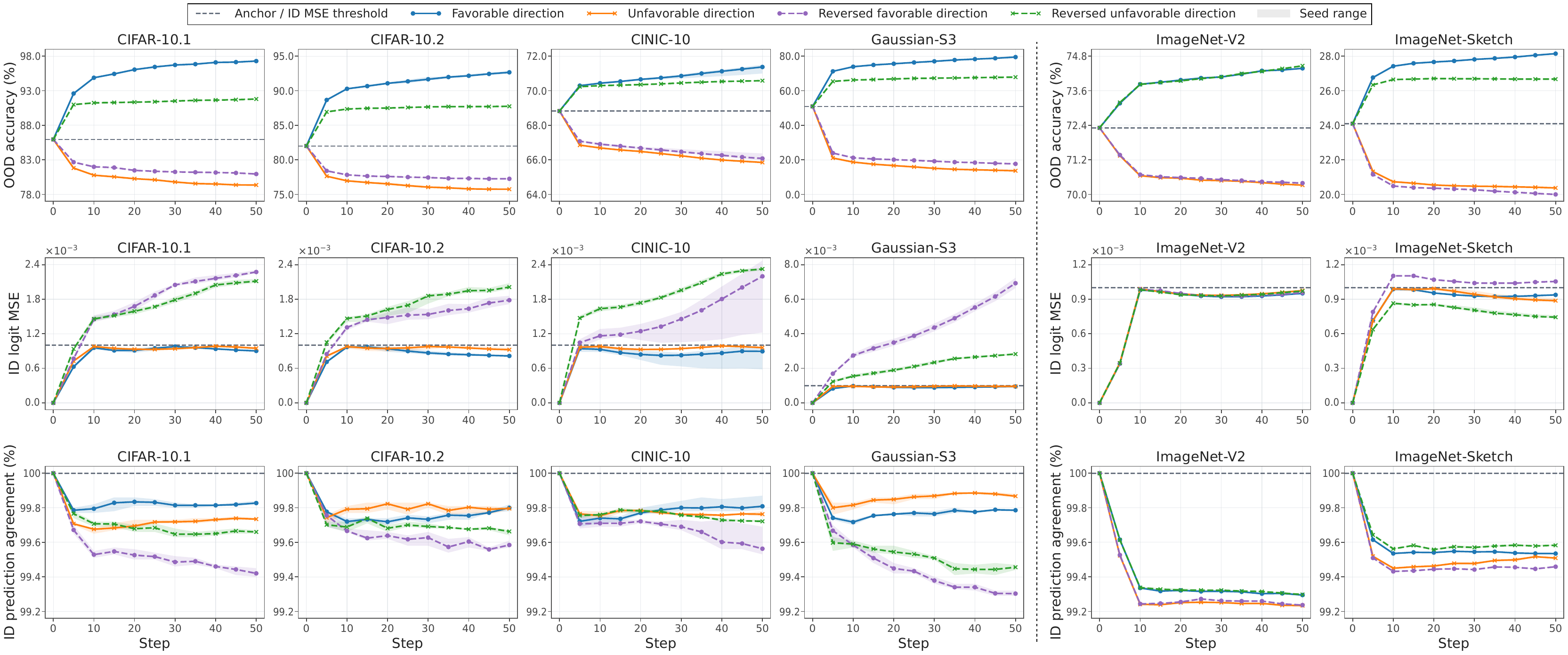} % can remove ID acc.
    \caption{\textbf{Effects of reversing weight displacements on OOD performance and ID preservation.} 
    We compare favorable and unfavorable search trajectories with their reflections about the anchor for ResNet-50 in the CIFAR-10 and ImageNet-1K settings. 
    From top to bottom, the rows report OOD accuracy, ID logit MSE, and ID prediction agreement with the anchor.
    Horizontal lines mark the anchor baselines and the ID logit MSE threshold of $10^{-3}$.
    Shaded regions show variation across random seeds.
    Reversing unfavorable displacements improves target accuracy, whereas reversing favorable displacements reduces it, linking displacement orientation to OOD behavior.
    ID prediction agreement with the anchor remains above $99\%$, although some direction-reversed trajectories exceed the logit MSE threshold.
    }
    \label{fig:best-worst-reverse}
\end{figure*}

\subsection{Directional Consistency and Reversal}\label{sec:direction}
\paragraph{Comparing favorable and unfavorable directions.}
To compare displacement directions independently of their magnitudes, we normalize each nonzero displacement as $\mathbf{u}_t=\Delta\boldsymbol{\theta}_t/\|\Delta\boldsymbol{\theta}_t\|_2$. We then compute the cosine similarity $\mathbf{u}_{\mathrm{best}}^{\top}\mathbf{u}_{\mathrm{worst}}$ between the favorable and unfavorable displacements from the same anchor. A negative cosine, corresponding to an angle greater than $90^\circ$, indicates that the two searches move in opposing rather than aligned directions.
Figure~\ref{fig:best-worst-direction} reports this comparison across architectures and OOD targets. On CIFAR-10, the favorable--unfavorable angle exceeds $90^\circ$ for all four targets with both ResNet-50 and DenseNet-121. The same pattern holds for ResNet-50 and ViT-Small on both ImageNet OOD targets. Thus, searches that improve and degrade target accuracy yield negatively aligned displacements across the evaluated settings. This association motivates the reversal experiment below, which directly tests whether changing the sign of a displacement also reverses its effect on OOD accuracy.

\paragraph{Consistency across steps and seeds.}
We next examine whether displacement directions remain consistent as exploration proceeds and whether they recur across random seeds.
Figure~\ref{fig:best-worst-direction} shows that anchor-relative displacements retain similar orientations across steps within each search branch. 
This pattern is evident at intermediate steps and persists during exploration, rather than appearing only at the endpoint.
This concerns the accumulated displacement and does not require every update to point in the same direction.
Across seeds, directions obtained for the same target and steering objective remain aligned.
Both favorable and unfavorable searches exhibit this pattern across the evaluated architectures and OOD targets.
These observations indicate repeatable directional structure within each search objective, rather than an orientation specific to one trajectory.

\paragraph{Reversing the displacement.}
Directional similarity alone does not establish how orientation affects accuracy. We therefore reflect each endpoint about the anchor while preserving its displacement magnitude:
\begin{equation}
\boldsymbol{\theta}_{\mathrm{rev},t} = \boldsymbol{\theta}_0-\Delta\boldsymbol{\theta}_t.
\label{eq:reverse}
\end{equation}
Figure~\ref{fig:best-worst-reverse} compares the favorable and unfavorable search trajectories with their corresponding direction-reversed trajectories for ResNet-50 in the CIFAR-10 and ImageNet-1K settings.
Across the evaluated targets, reversing an unfavorable displacement raises OOD accuracy above the anchor, whereas reversing a favorable displacement lowers it below the anchor.
This sign flip links displacement orientation to its generalization effect and suggests that even an unfavorable displacement can contain useful directional information.
After reversal, ID logit MSE remains within the threshold in some settings but exceeds it in others. Nevertheless, ID accuracy remains close to its anchor value, and prediction agreement stays above $99\%$ in all cases.
Overall, displacement reversal flips its effect on OOD accuracy, while ID prediction agreement remains high despite violations of the logit MSE threshold in some settings.

\begin{figure*}[t]
    \centering
    \includegraphics[width=1.0\linewidth]{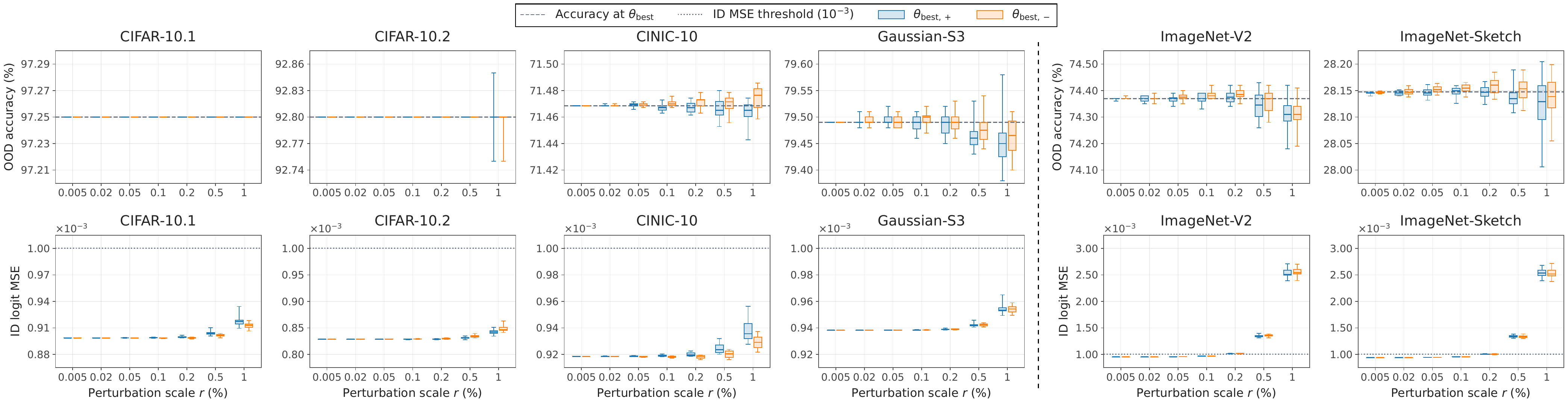}
    \caption{\textbf{Local stability around favorable weights.} For each selected ResNet-50 endpoint $\boldsymbol{\theta}_{\mathrm{best}}$, we sample 16 random unit directions and apply paired perturbations $\pm\boldsymbol{\delta}$ of magnitude $r\|\boldsymbol{\theta}_0\|_2$. Panels cover the CIFAR-10 and ImageNet-1K settings. The top row reports target accuracy with an endpoint reference; the bottom row reports ID logit MSE against the anchor, with a threshold of $10^{-3}$. At smaller radii, the sampled perturbations retain both target accuracy and approximate ID output agreement. At larger radii, target accuracy can remain stable even when ID drift exceeds the threshold.}
    % Larger perturbations may increase ID output drift.
    \label{fig:best-local-stability}
\end{figure*}

\begin{figure*}[t]
    \centering
    \includegraphics[width=1.0\linewidth]{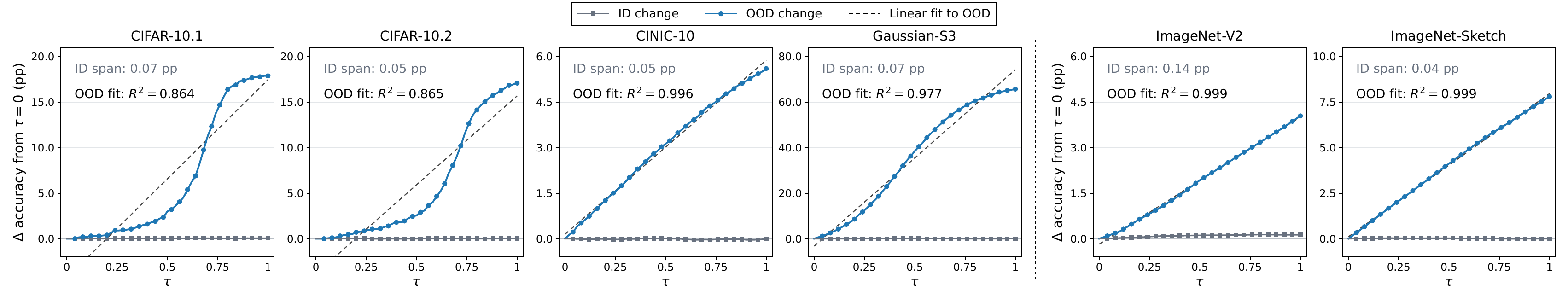}
    \caption{\textbf{ID and OOD accuracy changes along worst-to-best linear interpolation paths.} Weights are linearly interpolated as $\boldsymbol{\theta}(\tau)=(1-\tau)\boldsymbol{\theta}_{\mathrm{worst}}+\tau\boldsymbol{\theta}_{\mathrm{best}}$, with results shown at $\tau\in[0,1]$ at intervals of $0.04$. Panels show changes in ID and target OOD accuracy relative to $\tau=0$ for ResNet-50 in the CIFAR-10 and ImageNet-1K settings. ID span denotes the difference between the maximum and minimum ID accuracies over the sampled interpolation points. Dashed lines show linear fits to the OOD accuracy changes as a function of $\tau$, with $R^2$ indicating the goodness of fit. As the weights are linearly interpolated from $\boldsymbol{\theta}_{\mathrm{worst}}$ ($\tau=0$) to $\boldsymbol{\theta}_{\mathrm{best}}$ ($\tau=1$), OOD accuracy increases approximately linearly on several targets, while ID accuracy remains nearly unchanged.}
    \label{fig:worst-best-interpolate}
\end{figure*}

\begin{figure}
    \centering
    \includegraphics[width=1.0\linewidth]{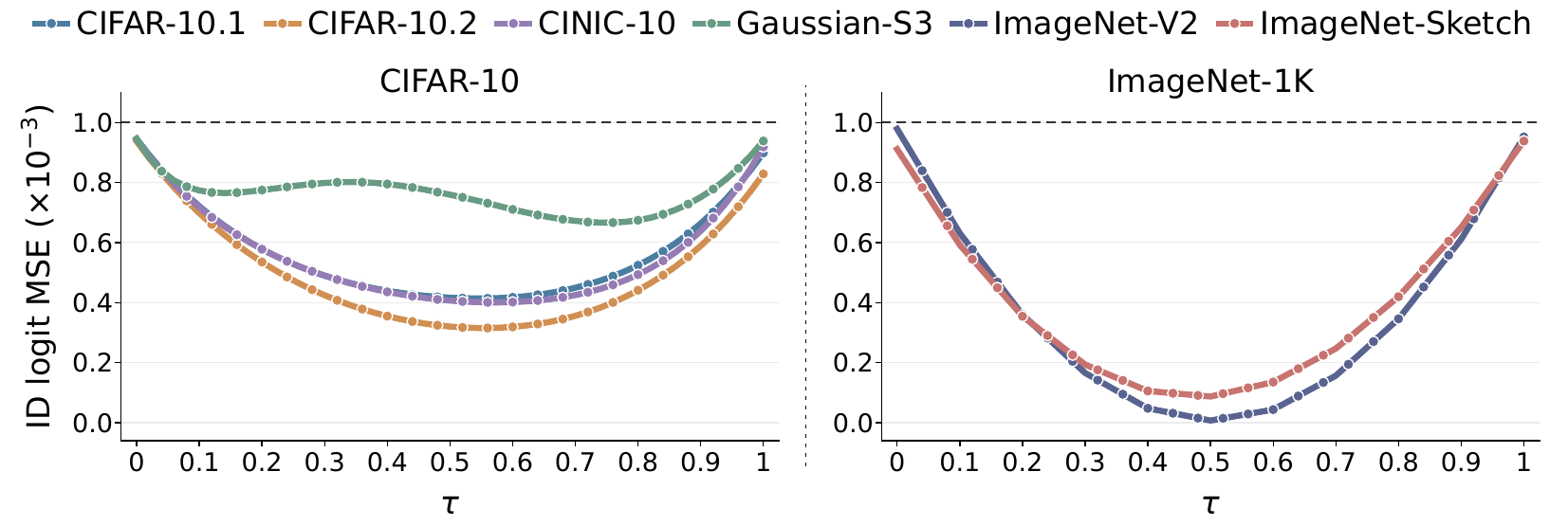}
    \caption{\textbf{ID output preservation along worst-to-best linear interpolation paths.} We linearly interpolate from $\boldsymbol{\theta}_{\mathrm{worst}}$ ($\tau=0$) to $\boldsymbol{\theta}_{\mathrm{best}}$ ($\tau=1$) and measure ID logit MSE against the anchor. Results are for ResNet-50 in the CIFAR-10 and ImageNet-1K settings. MSE remains below the $10^{-3}$ threshold at all interpolation points, indicating that approximate ID output agreement is maintained between the endpoints.}
    \label{fig:worst-best-interpolate-ID-MSE}
\end{figure}

\begin{figure*}[t]
    \centering
    \includegraphics[width=1.0\linewidth]{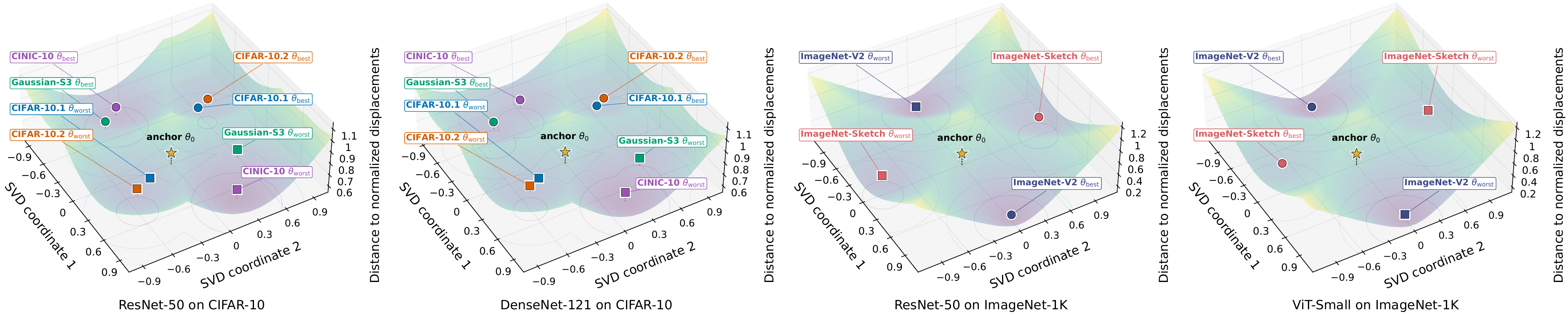}
    \caption{\textbf{Projected displacement directions across OOD targets.} Anchor-relative displacements to $\boldsymbol{\theta}_{\mathrm{best}}$ and $\boldsymbol{\theta}_{\mathrm{worst}}$ are normalized to unit length and projected onto two SVD coordinates. Panels show ResNet-50 and DenseNet-121 on CIFAR-10, and ResNet-50 and ViT-Small on ImageNet-1K. Colors identify targets and labels distinguish endpoints. Surface height measures distance to the original normalized displacements, rather than loss or accuracy. The projections illustrate differences across targets, but apparent proximity in two dimensions does not establish alignment in the full parameter space; supplementary cosine matrices provide that comparison.}
    \label{fig:distribution-dependence}
\end{figure*}

\begin{figure}
    \centering
    \includegraphics[width=1.0\linewidth]{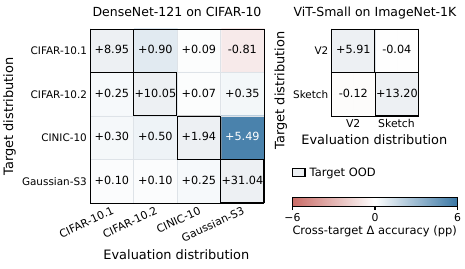}
    \caption{\textbf{Transfer of OOD accuracy gains across targets.} Rows identify the search target used to obtain $\boldsymbol{\theta}_{\mathrm{best}}$; columns identify the distribution on which the frozen weights are evaluated. Entries report accuracy changes from the same trained anchor, in percentage points, for DenseNet-121 on CIFAR-10 and ViT-Small on ImageNet-1K. Boxed diagonal entries measure gains on the labeled search set, while off-diagonal entries show limited and sometimes asymmetric transfer without further optimization.}
    \label{fig:cross-ood-target}
    \vspace{-1em}
\end{figure}

\subsection{Local Stability}\label{sec:stability}
Reversal probes orientation relative to the anchor. We next examine whether performance at the best endpoints is locally stable under weight perturbations:
\begin{equation}
\boldsymbol{\theta}_{\mathrm{best},\pm}
=
\boldsymbol{\theta}_{\mathrm{best}}\pm\boldsymbol{\delta},
\qquad
\boldsymbol{\delta}=r\|\boldsymbol{\theta}_0\|_2\boldsymbol{u},
\label{eq:stability}
\end{equation}
where $r\in[0.005\%,1\%]$ specifies the perturbation magnitude relative to $\|\boldsymbol{\theta}_0\|_2$, and $\boldsymbol{u}$ is a random unit vector. % obtained by normalizing a standard Gaussian vector
The perturbations $+\boldsymbol{\delta}$ and $-\boldsymbol{\delta}$ form a pair in opposite directions around the endpoint $\boldsymbol{\theta}_{\mathrm{best}}$. 
At each scale, we sample $16$ random directions and apply paired perturbations $\pm\boldsymbol{\delta}$, with the boxplots separately summarizing the results for each sign.
Figure~\ref{fig:best-local-stability} reports target accuracy and ID drift under perturbations of varying scales around $\boldsymbol{\theta}_{\mathrm{best}}$.
At small perturbation radii, OOD accuracy remains close to its endpoint value while ID outputs remain approximately unchanged.
At $r=0.2\%$ on Gaussian-S3, perturbing $\boldsymbol{\theta}_{\mathrm{best}}$ nearly preserves its $79.49\%$ OOD accuracy, with ID logit MSE below $10^{-3}$.
Larger perturbations lead to greater variation in OOD accuracy and, in the ImageNet-1K setting, ID logit MSE exceeding the $10^{-3}$ threshold.
Together, these results indicate that the favorable OOD gains are not confined to a single precisely selected weight configuration, but persist within a local neighborhood that also preserves ID behavior.

\subsection{Worst-to-Best Linear Connectivity}\label{sec:connectivity}
\label{sec:linear_connectivity}
Local stability describes behavior around an endpoint, but does not determine what happens between favorable and unfavorable solutions. We therefore interpolate directly from the worst weights to the best:
\begin{equation}
\boldsymbol{\theta}(\tau)
=(1-\tau)\boldsymbol{\theta}_{\mathrm{worst}}
+\tau\boldsymbol{\theta}_{\mathrm{best}},
\quad \tau\in[0,1].
\label{eq:linear_interpolation}
\end{equation}
Figure~\ref{fig:worst-best-interpolate} shows how ID and target OOD accuracy change during interpolation, using $\boldsymbol{\theta}_{\mathrm{worst}}$ ($\tau=0$) as the baseline. Results are reported for ResNet-50 in the CIFAR-10 and ImageNet-1K settings.
As the weights are linearly interpolated from $\boldsymbol{\theta}_{\mathrm{worst}}$ to $\boldsymbol{\theta}_{\mathrm{best}}$, OOD accuracy increases approximately linearly on several targets.
% The linear fits reach $R^2=0.996$ on CINIC-10, $0.999$ on ImageNet-V2, and $0.999$ on ImageNet-Sketch.
The linear fits yield $R^2$ values of $0.996$, $0.999$, and $0.999$ on CINIC-10, ImageNet-V2, and ImageNet-Sketch, respectively.
Meanwhile, ID accuracy remains nearly unchanged, with a maximum variation of $0.14$ percentage points across all displayed paths.

To assess whether ID logits are also preserved, we report ID logit MSE relative to the anchor along the same interpolation paths in Figure~\ref{fig:worst-best-interpolate-ID-MSE}.
Across all targets, MSE remains below the $10^{-3}$ threshold and is generally lower in the interior of the paths than at the endpoints.
These observations indicate that approximate ID output agreement extends to the sampled intermediate weights. 
Together, the accuracy and logit MSE results support linear connectivity between unfavorable and favorable OOD configurations under approximately preserved ID outputs.

\subsection{Distribution Dependence}\label{sec:distribution}
The directional consistency observed for a fixed target raises a further question: do different shifts share a common direction of OOD change? Figure~\ref{fig:distribution-dependence} compares the displacements from the same anchor to the best and worst endpoints found for each target. Each displacement is normalized to unit length and visualized using two SVD coordinates, allowing us to compare orientation independently of search distance. Across all four model--dataset settings, the projected directions vary with the target distribution. CIFAR-10.1 and CIFAR-10.2 exhibit similar orientations, while CINIC-10 and Gaussian-S3 occupy distinct regions; ImageNet-V2 and ImageNet-Sketch also yield separated directions for both architectures. 
These results indicate that the searches recover target-dependent displacement directions rather than a single shared direction across shifts.

To examine whether the accuracy improvements extend beyond the search target, we evaluate the weights $\boldsymbol{\theta}_{\mathrm{best}}$ across distributions.
Figure~\ref{fig:cross-ood-target} reports cross-target accuracy changes relative to the anchor for DenseNet-121 on CIFAR-10 and ViT-Small on ImageNet-1K.
Transfer between CIFAR-10.1 and CIFAR-10.2 is limited despite their similar projected directions, and cross-target accuracy changes on ImageNet are small. However, targeting CINIC-10 improves Gaussian-S3 accuracy by 5.49 percentage points, compared with 0.25 points in reverse.
These results show that accuracy improvements transfer selectively and asymmetrically across targets, with similar projected directions not necessarily yielding transfer.

%% file: sec/5_conclusion.tex
\section{Conclusion}
\label{sec:conclusion}
Our analysis shows that small changes to trained weights can produce different OOD accuracies while approximately preserving logits on a fixed ID probe set. Target-guided searches reveal repeatable displacement directions, and reversing a displacement can reverse its effect on target accuracy. Local perturbations and interpolation further show that the observed outcomes extend around and between selected configurations. Yet the directions and their benefits depend on the target distribution, with limited transfer across shifts. These findings motivate studying OOD generalization through the behaviors compatible with evaluated ID outputs, beyond the outcome returned by training.

The present exploration requires target labels. Finding favorable directions without labels and predicting their transfer across shifts remain open challenges.

\section*{LLM Usage Statement}
We used ChatGPT to assist in refining author-produced text, related work, code implementation, and experiment design, execution, and result analysis. Its involvement in these activities was limited to assistance. No AI tools were used to prepare visual materials, create or annotate data, or develop research ideas, hypotheses, claims, or conclusions. 
We are responsible for the submitted content.

%% file: sec/X_suppl.tex
\clearpage

% Reset counters
% \setcounter{page}{1}
\setcounter{section}{0}
\setcounter{subsection}{0}
\setcounter{subsubsection}{0}

\renewcommand{\thesection}{\Alph{section}}
\renewcommand{\thesubsection}{\thesection.\arabic{subsection}}
\renewcommand{\thesubsubsection}{\thesubsection.\arabic{subsubsection}}

\maketitlesupplementary

% Show supplementary sections and subsections
\addtocontents{toc}{\protect\setcounter{tocdepth}{2}}

\renewcommand{\contentsname}{Contents}
\tableofcontents

\section{Implementation Details}
\label{sec:supp_implementation}

\subsection{Datasets}
\label{sec:supp_setup}

\paragraph{CIFAR-10 setting.}
We use the complete CIFAR-10 test set~\cite{krizhevsky2009learning} of 10,000 images as the ID probe and consider four OOD targets: CIFAR-10.1~\cite{recht2018cifar}, CIFAR-10.2~\cite{lu2020harder}, CINIC-10~\cite{darlow2018cinic}, and CIFAR-10-C~\cite{hendrycks2019benchmarking}.
For CIFAR-10.1~\cite{recht2018cifar}, we use the v6 release containing 2,000 images.
For CIFAR-10.2~\cite{lu2020harder}, we use the test split containing 2,000 images.
For CINIC-10~\cite{darlow2018cinic}, we use the 70,000 ImageNet-origin images in its test split, excluding the CIFAR-origin component.
For CIFAR-10-C~\cite{hendrycks2019benchmarking}, we focus on the Gaussian-noise condition at severity 3, denoted Gaussian-S3, which contains 10,000 images. 
The classification task comprises 10 classes, and all four OOD targets retain the same class set as CIFAR-10.
All images are processed as $32\times32$ RGB inputs. Pixel values are scaled to $[0,1]$ and normalized using channelwise mean $(0.4914,0.4822,0.4465)$ and standard deviation $(0.2471,0.2435,0.2616)$. We apply this deterministic preprocessing to ID and OOD images, without random cropping, flipping, or test-time augmentation.

\paragraph{ImageNet-1K setting.}
We use the complete ImageNet-1K validation set~\cite{deng2009imagenet} of 50,000 images as the ID probe and consider ImageNet-V2~\cite{recht2019imagenet} and ImageNet-Sketch~\cite{wang2019global} as OOD targets. 
ImageNet-V2~\cite{recht2019imagenet} uses the threshold-0.7 split of 10,000 images, while ImageNet-Sketch~\cite{wang2019global} contains 50,889 images. 
Both OOD targets cover the same 1,000 object classes as ImageNet-1K~\cite{deng2009imagenet}.
We follow the preprocessing associated with each pretrained checkpoint. ResNet-50 inputs are resized to a shorter side of 256 using bilinear interpolation and center-cropped to $224\times224$. Pixel values are then normalized using mean $(0.485,0.456,0.406)$ and standard deviation $(0.229,0.224,0.225)$. ViT-Small inputs are resized to a shorter side of 248 using bicubic interpolation, center-cropped to $224\times224$, and normalized using mean and standard deviation 0.5 in each channel. For each model, the same preprocessing is applied to ID and OOD images throughout exploration and evaluation.

\paragraph{Data used by the search.}
Each search uses the complete ID probe together with one labeled OOD target. 
The ID probe constrains the explored weights through logit matching with the anchor, while the OOD target defines the cross-entropy objective that guides the search. 
For each target, one branch searches toward lower target cross-entropy and the other toward higher target cross-entropy. 
The function-matching and target losses are computed over the complete ID and OOD datasets, respectively.

\subsection{Models}

\paragraph{Main CIFAR-10 classifiers.}
In the CIFAR-10 setting, we use ResNet-50~\cite{he2016deep} and DenseNet-121~\cite{huang2017densely}, representing residual and densely connected convolutional architectures, respectively.
We initialize both models from the pretrained CIFAR-10 checkpoints released by \texttt{PyTorch\_CIFAR10}.
The ResNet-50 checkpoint uses a CIFAR-specific $3\times3$, stride-1 input convolution followed by four bottleneck stages with depths $[3,4,6,3]$ and a 10-class classification head. 
It contains 23,520,842 parameters, all of which are included in the exploration. 
Its anchor accuracy on the complete CIFAR-10 test set is 93.65\%.
The DenseNet-121 checkpoint uses four dense blocks with depths $[6,12,24,16]$ and a 10-class classification head. 
It contains 6,956,426 parameters, all of which are included in the exploration. 
Its anchor accuracy on the complete CIFAR-10 test set is 94.06\%.
For the supplementary architecture comparison, we additionally evaluate ResNet-18, VGG-16-BN, and MobileNetV2 using pretrained CIFAR-10 checkpoints from the same repository, and RepVGG-A0 using the \texttt{cifar10\_repvgg\_a0-ef08a50e.pt} checkpoint from \texttt{chenyaofo/pytorch-cifar-models}.
For each architecture, the same pretrained checkpoint serves as the anchor across all OOD targets and search seeds.

\paragraph{ImageNet-1K classifiers.}
In the ImageNet-1K setting, we use ResNet-50~\cite{he2016deep} and ViT-Small~\cite{dosovitskiy2021image}, representing convolutional and transformer-based image classifiers, respectively.
The ResNet-50 model is initialized from the \texttt{IMAGENET1K\_V1} checkpoint provided by \texttt{torchvision}. 
It uses four bottleneck stages with depths $[3,4,6,3]$ and retains its 1,000-class classification head. The model contains 25,557,032 parameters, all of which are included in the exploration. Its anchor accuracy on the complete ImageNet-1K validation set is 76.15\%.
The ViT-Small model is initialized from the ViT-S/16 AugReg checkpoint provided by \texttt{timm}. It uses $16\times16$ input patches, 12 Transformer blocks, a hidden dimension of 384, and a 1,000-class classification head. The checkpoint is pretrained on ImageNet-21K and fine-tuned on ImageNet-1K. The model contains 22,050,664 parameters, all of which are included in the exploration. Its anchor accuracy on the complete ImageNet-1K validation set is 81.38\%.
For each architecture, the same pretrained checkpoint serves as the anchor across all OOD targets and search seeds.

\paragraph{Explored parameters.}
The exploration includes all learned weights, biases, and affine normalization coefficients. These tensors are flattened and concatenated into a parameter vector $\boldsymbol{\theta}\in\mathbb{R}^{P}$, which defines the full parameter search space for each model.
Non-parameter buffers are excluded from $\boldsymbol{\theta}$ and remain fixed at their anchor values throughout the exploration process, including batch-normalization running statistics.

\subsection{Weight Exploration Procedure}
\label{sec:supp_exploration}

Each exploration iteration computes a curvature-filtered steering direction, applies a trial step followed by ID restoration, and accepts the candidate only if the ID function-matching constraint holds.
The procedure follows Eqs.~\eqref{eq:hnc_steering} and~\eqref{eq:hnc_update}, with a Gaussian initialization for the first steering step.
Algs.~\ref{alg:supp_hnc} and~\ref{alg:supp_restoration} specify the search and restoration procedures, and Table~\ref{tab:supp_hyperparameters} lists their control parameters.

\paragraph{Curvature-filtered steering.}
Let $\boldsymbol{\theta}_t\in\mathbb{R}^{P}$ denote the parameter vector after $t$ accepted exploration steps, where $\boldsymbol{\theta}_0$ is the trained anchor and $P$ is the number of explored scalar parameters. The ID probe contains $n$ inputs $\{\mathbf{x}_i\}_{i=1}^{n}$, and $\mathbf{f}_{\boldsymbol{\theta}}(\mathbf{x}_i)\in\mathbb{R}^{C}$ is the corresponding logit vector. Here, $C=10$ in the CIFAR-10 setting and $C=1000$ in the ImageNet-1K setting. We stack the ID logits and define their Jacobian at the current weights as:
\begin{equation}
\mathbf{z}(\boldsymbol{\theta}) = \begin{bmatrix}\mathbf{f}_{\boldsymbol{\theta}}(\mathbf{x}_1)\\[-2pt]\vdots\\[-2pt]\mathbf{f}_{\boldsymbol{\theta}}(\mathbf{x}_n)\end{bmatrix}\in\mathbb{R}^{nC},\quad
\mathbf{J}_t = \left.\frac{\partial\mathbf{z}(\boldsymbol{\theta})}{\partial\boldsymbol{\theta}}\right|_{\boldsymbol{\theta}=\boldsymbol{\theta}_t}\in\mathbb{R}^{nC\times P}.
\label{eq:supp_stacked_jacobian}
\end{equation}
For the ID function-matching loss in Eq.~\eqref{eq:fm}, the Gauss--Newton approximation to its Hessian is $\mathbf{G}_t=\frac{2}{nC}\mathbf{J}_t^{\top}\mathbf{J}_t$. For any parameter-space vector $\mathbf{v}\in\mathbb{R}^{P}$, its action is:
\begin{equation}
\mathbf{G}_t\mathbf{v}=\frac{2}{nC}\mathbf{J}_t^{\top}(\mathbf{J}_t\mathbf{v}).
\label{eq:supp_gn_product}
\end{equation}
Here, $(\cdot)^{\top}$ denotes transpose. We compute these products using Jacobian--vector and vector--Jacobian products accumulated over the complete ID probe dataset, without explicitly constructing $\mathbf{J}_t$ or $\mathbf{G}_t$.

The damping coefficient is fixed within each search as $\mu=\mu_{\mathrm{rel}}\widehat{\lambda}_{\max}(\mathbf{G}_0)$, where $\mu_{\mathrm{rel}}=10^{-4}$ and $\widehat{\lambda}_{\max}(\mathbf{G}_0)$ is estimated using 10 power iterations. The curvature operator $\mathbf{G}_t$ is evaluated at the current weights at each exploration step. We use $\beta=+1$ for the lower-loss branch and $\beta=-1$ for the higher-loss branch. To initialize the first step, we draw a seeded vector $\boldsymbol{\xi}_0\sim\mathcal{N}(\mathbf{0},\mathbf{I})$, where $\mathbf{0}\in\mathbb{R}^{P}$ and $\mathbf{I}\in\mathbb{R}^{P\times P}$ are the zero vector and identity matrix. The right-hand side supplied to the curvature filter is:
\begin{equation}
\mathbf{g}_t=
\begin{cases}
\boldsymbol{\xi}_0, & t=0,\\
-\beta\nabla_{\boldsymbol{\theta}}\mathcal{L}_{\mathrm{OOD}}(\boldsymbol{\theta}_t), & t\geq1.
\end{cases}
\label{eq:supp_steering_rhs}
\end{equation}
The Gaussian vector is used only for the first exploration step. All subsequent steps use the target gradient accumulated over the complete labeled OOD target. We obtain the filtered direction by solving:
\begin{equation}
\left(\mathbf{I}+\mathbf{G}_t/\mu\right)\mathbf{d}_t=\mathbf{g}_t.
\label{eq:supp_filtered_direction}
\end{equation}
For $t\geq1$, this is the matrix-free implementation of Eq.~\eqref{eq:hnc_steering}. The conjugate-gradient solver uses at most 20 iterations, a relative residual tolerance of $10^{-8}$, and a zero initial iterate for each solve. The vector $\mathbf{d}_t$ is used directly in the steering update, without unit normalization.

\paragraph{Function restoration and candidate acceptance.}
The filtered direction produces the trial weights:
\begin{equation}
\widetilde{\boldsymbol{\theta}}_t=\boldsymbol{\theta}_t+\eta\mathbf{d}_t,
\label{eq:supp_trial_step}
\end{equation}
where $\eta>0$ is the current steering step size. Starting from $\boldsymbol{\vartheta}_{t,0}=\widetilde{\boldsymbol{\theta}}_t$, we apply $R=5$ gradient-descent restoration updates with a fixed step size $\alpha=0.1$:
\begin{equation}
\boldsymbol{\vartheta}_{t,k+1}=\boldsymbol{\vartheta}_{t,k}-\alpha\nabla_{\boldsymbol{\theta}}\mathcal{L}_{\mathrm{FM}}(\boldsymbol{\vartheta}_{t,k}),\quad k=0,\ldots,R-1.
\label{eq:supp_restoration}
\end{equation}
The candidate is $\boldsymbol{\theta}_{\mathrm{cand}}=\boldsymbol{\vartheta}_{t,R}=\mathcal{R}_{\alpha}^{R}(\widetilde{\boldsymbol{\theta}}_t)$, using the restoration operator defined in the main paper. The restoration step size remains fixed across updates and trials.

With the ID function-matching threshold set to $\epsilon=10^{-3}$, a finite candidate is accepted when:
\begin{equation}
\mathcal{L}_{\mathrm{FM}}(\boldsymbol{\theta}_{\mathrm{cand}})\leq\epsilon.
\label{eq:supp_constraint}
\end{equation}
After acceptance, we set $\boldsymbol{\theta}_{t+1}=\boldsymbol{\theta}_{\mathrm{cand}}$. If the candidate or its function-matching loss is non-finite, or if the constraint is violated, we halve $\eta$ and form a new trial from the same $\boldsymbol{\theta}_t$ and $\mathbf{d}_t$. Each trial restarts restoration from its own trial weights. The initial and minimum steering step sizes are $\eta_0=10^{-2}$ and $\eta_{\min}=10^{-5}$, respectively. The successful value of $\eta$ is retained for the next exploration step. A branch terminates after $T=50$ accepted steps, when no $\eta\geq\eta_{\min}$ produces an acceptable candidate, or when the computed steering direction is zero or non-finite. Rejected trials do not advance the exploration-step index $t$.

\begin{algorithm}[t]
\caption{HNC exploration for one target branch}
\label{alg:supp_hnc}
\small
\begin{algorithmic}[1]
\Require Anchor $\boldsymbol{\theta}_0$, ID probe $\mathcal{D}_{\mathrm{ID}}$, labeled target $\mathcal{D}_{\mathrm{OOD}}$, branch $\beta\in\{+1,-1\}$, and random seed
\Require Controls in Table~\ref{tab:supp_hyperparameters}
\State Cache anchor logits and record anchor metrics
\State Draw seeded $\boldsymbol{\xi}_0\sim\mathcal{N}(\mathbf{0},\mathbf{I})$; estimate $\widehat{\lambda}_{\max}(\mathbf{G}_0)$ using 10 power iterations
\State $\mu\gets\mu_{\mathrm{rel}}\widehat{\lambda}_{\max}(\mathbf{G}_0)$; $\eta\gets\eta_0$; $K\gets0$; $\mathcal{S}\gets[\boldsymbol{\theta}_0]$
\State $\boldsymbol{\theta}_{\min}\gets\boldsymbol{\theta}_0$; $\boldsymbol{\theta}_{\max}\gets\boldsymbol{\theta}_0$; $\ell_{\min}\gets\mathcal{L}_{\mathrm{OOD}}(\boldsymbol{\theta}_0)$; $\ell_{\max}\gets\ell_{\min}$
\For{$t=0,\ldots,T-1$}
    \State Construct the matrix-free operator $\mathbf{G}_t$ at $\boldsymbol{\theta}_t$
    \If{$t=0$}
        \State $\mathbf{g}_t\gets\boldsymbol{\xi}_0$
    \Else
        \State $\mathbf{g}_t\gets-\beta\nabla_{\boldsymbol{\theta}}\mathcal{L}_{\mathrm{OOD}}(\boldsymbol{\theta}_t)$
    \EndIf
    \State $\mathbf{d}_t\gets\Call{CG}{\mathbf{I}+\mathbf{G}_t/\mu,\mathbf{g}_t}$
    \State \textbf{if} $\mathbf{d}_t$ is zero or non-finite \textbf{then break}
    \State $\mathrm{accepted}\gets\mathrm{false}$
    \While{$\eta\geq\eta_{\min}$}
        \State $\boldsymbol{\theta}_{\mathrm{cand}}\gets\Call{Restore}{\boldsymbol{\theta}_t+\eta\mathbf{d}_t,\alpha,R}$
        \If{$\boldsymbol{\theta}_{\mathrm{cand}}$ is finite}
            \State $\ell_{\mathrm{cand}}\gets\mathcal{L}_{\mathrm{FM}}(\boldsymbol{\theta}_{\mathrm{cand}})$
            \If{$\ell_{\mathrm{cand}}$ is finite and $\ell_{\mathrm{cand}}\leq\epsilon$}
                \State $\mathrm{accepted}\gets\mathrm{true}$; \textbf{break}
            \EndIf
        \EndIf
        \State $\eta\gets\eta/2$
    \EndWhile
    \State \textbf{if not} $\mathrm{accepted}$ \textbf{then break}
    \State $\boldsymbol{\theta}_{t+1}\gets\boldsymbol{\theta}_{\mathrm{cand}}$; $K\gets t+1$; $\ell_K\gets\mathcal{L}_{\mathrm{OOD}}(\boldsymbol{\theta}_K)$
    \State Record $\mathcal{L}_{\mathrm{FM}}(\boldsymbol{\theta}_K)$, $\ell_K$, and $\eta$
    \If{$\ell_K<\ell_{\min}$}
        \State $\ell_{\min}\gets\ell_K$; retain a copy of $\boldsymbol{\theta}_K$ as $\boldsymbol{\theta}_{\min}$
    \EndIf
    \If{$\ell_K>\ell_{\max}$}
        \State $\ell_{\max}\gets\ell_K$; retain a copy of $\boldsymbol{\theta}_K$ as $\boldsymbol{\theta}_{\max}$
    \EndIf
    \State \textbf{if} $5\mid K$ \textbf{then} save $\boldsymbol{\theta}_K$ in $\mathcal{S}$ and record scheduled metrics
\EndFor
\State Save $\boldsymbol{\theta}_K$ in $\mathcal{S}$ and record its metrics if not already saved
\State \Return $\mathcal{S},\boldsymbol{\theta}_{\min},\ell_{\min},\boldsymbol{\theta}_{\max},\ell_{\max}$
\end{algorithmic}
\end{algorithm}

\begin{algorithm}[t]
\caption{ID function restoration}
\label{alg:supp_restoration}
\small
\begin{algorithmic}[1]
\Require ID function-matching loss $\mathcal{L}_{\mathrm{FM}}$ defined using the cached anchor logits
\Function{Restore}{$\boldsymbol{\vartheta},\alpha,R$}
    \For{$k=0,\ldots,R-1$}
        \State $\boldsymbol{\vartheta}\gets\boldsymbol{\vartheta}-\alpha\nabla_{\boldsymbol{\theta}}\mathcal{L}_{\mathrm{FM}}(\boldsymbol{\vartheta})$
    \EndFor
    \State \Return $\boldsymbol{\vartheta}$
\EndFunction
\end{algorithmic}
\end{algorithm}

\begin{table}[t]
\centering
\caption{\textbf{Controls for each stage of exploration.} The groups specify curvature-filtered steering, restoration and acceptance, and search recording in Algorithms~\ref{alg:supp_hnc} and~\ref{alg:supp_restoration}.}
\label{tab:supp_hyperparameters}
\small
\setlength{\tabcolsep}{3pt}
\renewcommand{\arraystretch}{1.10}
\begin{tabular*}{\columnwidth}{@{\extracolsep{\fill}}lr@{}}
\toprule
Control & Setting \\
\midrule
\multicolumn{2}{@{}l}{\textit{Target steering and curvature filtering}} \\
\cmidrule(lr){1-2}
Branch coefficient $\beta$ & $+1$ / $-1$ \\
First-step initialization & $\mathcal{N}(\mathbf{0},\mathbf{I})$ \\
Relative damping $\mu_{\mathrm{rel}}$ & $10^{-4}$ \\
Power iterations & 10 \\
Maximum CG iterations & 20 \\
CG relative residual tolerance & $10^{-8}$ \\
CG initial iterate & Zero \\
Steering-direction normalization & None \\
Initial steering step $\eta_0$ & $10^{-2}$ \\
Minimum steering step $\eta_{\min}$ & $10^{-5}$ \\
Steering backtracking factor & $0.5$ \\
\addlinespace[4pt]
\multicolumn{2}{@{}l}{\textit{ID restoration and acceptance}} \\
\cmidrule(lr){1-2}
ID MSE threshold $\epsilon$ & $10^{-3}$ \\
Restoration updates per trial $R$ & 5 \\
Fixed restoration step $\alpha$ & $0.1$ \\
\addlinespace[4pt]
\multicolumn{2}{@{}l}{\textit{Search budget and recording}} \\
\cmidrule(lr){1-2}
Accepted-step budget $T$ & 50 \\
Trajectory saving interval & 5 accepted steps \\
Additional trajectory saves & Anchor and terminal \\
Endpoint initialization & Anchor \\
Endpoint tracking & Every accepted step \\
\bottomrule
\end{tabular*}
\end{table}

\paragraph{Search trajectories and computational details.}
For each model--target pair and search seed, the lower- and higher-loss branches start from the same trained anchor and are run separately. The seeded Gaussian vector initializes the first steering step of each branch. 
% Each branch allows at most $T=50$ accepted steps along its search trajectory.

Let $K$ denote the current number of accepted steps in a search branch and $\mathcal{S}$ the ordered sequence of saved trajectory checkpoints.
Trajectory checkpoints and evaluation metrics are recorded at the anchor, every fifth accepted step, and termination, without duplicating the terminal weights $\boldsymbol{\theta}_K$ in $\mathcal{S}$.
ID function-matching loss, OOD cross-entropy, and the accepted steering step size are recorded at every accepted step.
Independently of trajectory saving, each branch retains the minimum- and maximum-OOD-loss weights over the anchor and all accepted iterates; comparing these candidates across branches determines the final endpoints.

Target gradients are accumulated over the complete labeled OOD target dataset.
Gauss--Newton products and restoration gradients are accumulated over the complete ID probe dataset.
For computation, the datasets are partitioned into execution batches, and batch contributions are accumulated with the normalization specified by the full-dataset losses.
Each power iteration and each conjugate-gradient iteration applies one complete-ID Gauss--Newton product.

\begin{table*}[ht]
\centering
\caption{\textbf{Evaluation protocol for OOD variation.} We measure OOD performance alongside ID drift and examine displacement geometry, reversal, local stability, linear connectivity, cross-target transfer, and variation across seeds, architectures, and editable parameter scopes.}
\label{tab:supp_evaluation_metrics}
\fontsize{7pt}{7pt}\selectfont
\setlength{\tabcolsep}{5pt}
\renewcommand{\arraystretch}{1.15}
\begin{tabular}{@{}p{0.18\textwidth}p{0.4\textwidth}p{\dimexpr0.42\textwidth-20pt\relax}@{}}
\toprule
\textbf{Analysis} & \textbf{Research question} & \textbf{Reported measurements and visualizations} \\
\midrule
Endpoints and trajectories & How much can OOD accuracy vary under approximately preserved ID outputs? & ID and OOD accuracy; OOD endpoint gap; ID logit MSE; relative endpoint displacement. \\
\midrule
Directional consistency & Do favorable and unfavorable directions separate and remain consistent across steps and seeds? & Endpoint angle; displacement orientations across steps and seeds. \\
\midrule
Displacement reversal & Does reversing a displacement reverse its OOD effect while preserving ID behavior? & OOD accuracy; ID accuracy, logit MSE, and prediction agreement. \\
\midrule
Local perturbations & Are endpoint OOD outcomes stable under small weight perturbations, and how much do ID outputs drift? & OOD accuracy and ID logit MSE boxplots, separately for positive and negative perturbations. \\
\midrule
Linear connectivity & How do ID and OOD behavior change between the selected endpoints? & ID and OOD accuracy changes; ID accuracy span; ID logit MSE; OOD cross-entropy; OOD accuracy fit $R^2$. \\
\midrule
Cross-target geometry & How do displacement directions differ across targets? & Full-parameter cosine similarities; two-dimensional SVD projections and distance surfaces. \\
\midrule
Cross-target transfer & Do gains on one target transfer to other targets? & OOD accuracy changes from the anchor on each evaluation target. \\
\midrule
Architectures \& editable scopes & How does OOD variation depend on the architecture and editable parameters? & Endpoint OOD accuracy changes from the anchor across architectures and editable parameter scopes. \\
\midrule
Consistency across seeds & Do endpoint and reversal outcomes recur across search seeds? & ID and OOD accuracies of the anchor, selected endpoints, and reversed endpoints for each displayed seed. \\
\bottomrule
\end{tabular}
\end{table*}

\subsection{Evaluation Protocol}
\label{sec:supp_evaluation}

Table~\ref{tab:supp_evaluation_metrics} summarizes the analyses and measurements.

\noindent\textbf{Shared measurements.}
ID logit MSE and OOD cross-entropy follow Eqs.~\eqref{eq:fm} and~\eqref{eq:target_ce}, respectively.
Accuracies and prediction agreement are reported as percentages; accuracy differences are expressed in percentage points and use the anchor as reference unless stated otherwise.

\noindent\textbf{Endpoint selection.}
We select $\boldsymbol{\theta}_{\mathrm{best}}$ and $\boldsymbol{\theta}_{\mathrm{worst}}$ by minimizing and maximizing OOD cross-entropy over the anchor and all accepted iterates from both branches. Their accuracies are then evaluated on the same labeled target set.

\noindent\textbf{Weight displacement.}
Relative displacement from the anchor is measured in the search parameter space and reported at selected endpoints; it is not a search constraint.

\noindent\textbf{Directional similarity.}
We compare unit anchor-relative displacements in the full parameter space, pairing favorable and unfavorable endpoints within the same model, target, and seed and examining the consistency of same-branch directions across search steps and random seeds.

\noindent\textbf{Displacement reversal.}
Reflections in Eq.~\eqref{eq:reverse} are evaluated without further optimization or restoration, including those exceeding the original ID logit MSE threshold.

\noindent\textbf{Local perturbations.}
We extend Eq.~\eqref{eq:stability} to both endpoint types to evaluate local stability under weight perturbations:
\begin{equation}
\begin{aligned}
\boldsymbol{\theta}_{\mathrm{b},\pm} &= \boldsymbol{\theta}_{\mathrm{b}}\pm\boldsymbol{\delta},\\
\boldsymbol{\delta} &= r\|\boldsymbol{\theta}_0\|_2\mathbf{u},\\
\mathrm{b}&\in\{\mathrm{best},\mathrm{worst}\},\\
r&\in\{0.005\%,0.02\%,0.05\%,0.1\%,0.2\%,0.5\%,1\%\}.
\end{aligned}
\label{eq:supp_perturbation}
\end{equation}
For each endpoint and each perturbation radius, we independently sample 16 standard Gaussian vectors and normalize them to unit length.
The two perturbations in each pair have equal magnitudes and opposite directions.
Applying paired positive and negative perturbations yields a total of 32 weights per radius; OOD accuracy and ID logit MSE are summarized separately by sign.

\noindent\textbf{Linear connectivity.}
We evaluate Eq.~\eqref{eq:linear_interpolation} at $\tau=0,0.02,\ldots,1$, without restoration, and use all points to compute ID accuracy span and the affine OOD accuracy fit $R^2$.
For visual clarity, accuracy markers are shown at $\tau=0,0.04,\ldots,1$.
Accuracy changes are measured relative to $\tau=0$, while ID logit MSE is relative to the anchor.

\noindent\textbf{Cross-target geometry.}
For each model and seed, unit endpoint displacements across targets are stacked as rows for uncentered SVD; the first two right singular vectors define the display plane.
Cosines are computed before projection, and surface height is the full-space distance from an embedded plane point to the nearest unit displacement.

\noindent\textbf{Cross-target transfer.}
The endpoint $\boldsymbol{\theta}_{\mathrm{best}}$ selected on one target is evaluated on all targets in the same label space without further optimization.
Accuracy changes on each evaluation target are measured relative to the shared anchor.

\noindent\textbf{Architectures and editable scopes.}
On CIFAR-10, we compare ResNet-18, ResNet-50, VGG-16-BN, DenseNet-121, MobileNetV2, and RepVGG-A0 on all four OOD targets, measuring endpoint accuracy changes from each architecture's anchor.
For ResNet-50, we compare full-model editing with updates restricted to Layer1--Layer4 individually or the classifier, keeping other parameters fixed.

\noindent\textbf{Consistency across seeds.}
For each model--target pair, the displayed seeds 0--3 share the same anchor.
We report ID and OOD accuracies for each seed, comparing the anchor, selected endpoints, and their reversed counterparts.

\section{Additional Results and Analysis}
\label{sec:supp_results}

\subsection{OOD Variation under Preserved ID}
\label{sec:supp-ood-variation}

\begin{figure*}[t]
    \centering
    \includegraphics[width=1.0\linewidth]{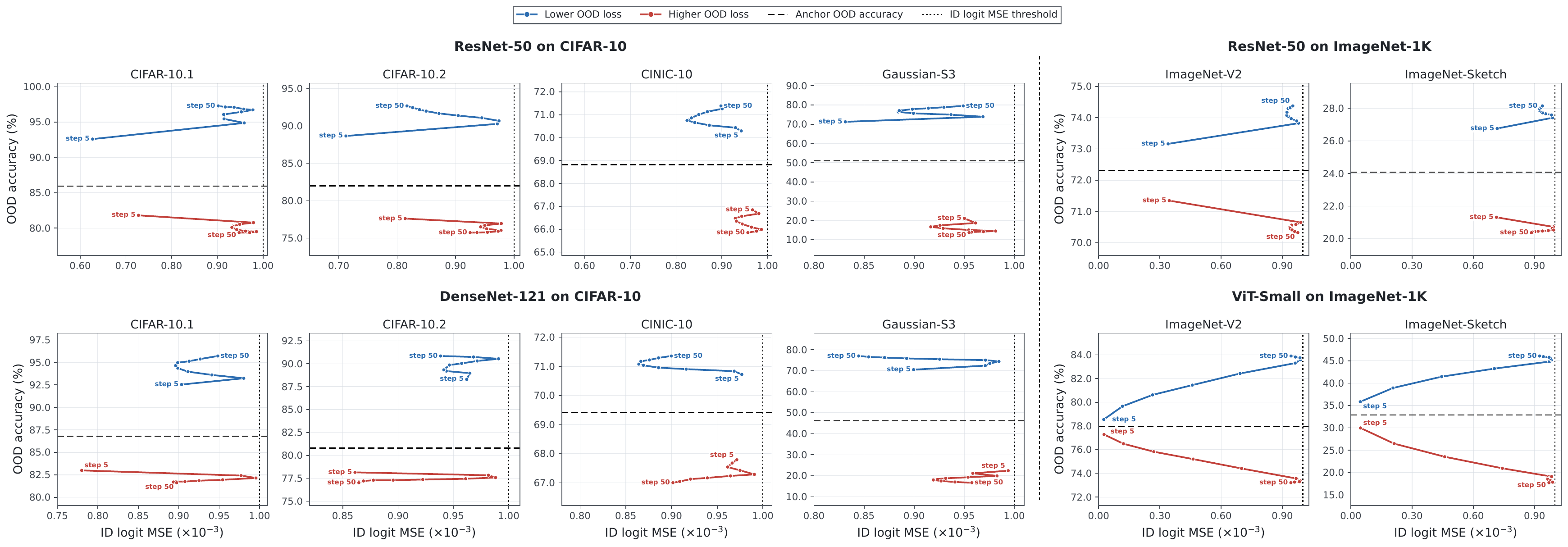}
    \caption{
    \textbf{OOD accuracy and ID output drift along target-guided search trajectories.}
    Panels show ResNet-50 and DenseNet-121 on CIFAR-10, and ResNet-50 and ViT-Small on ImageNet-1K.
    Each trajectory plots target OOD accuracy against ID logit MSE relative to the anchor.
    Blue and red curves correspond to searches toward lower and higher OOD loss, respectively.
    Markers denote sampled search steps and are connected in iteration order; labels identify steps 5 and 50.
    Horizontal dashed lines mark the anchor's OOD accuracy, and vertical dotted lines mark the ID logit MSE threshold of $10^{-3}$.
    The two search directions reach substantially different OOD accuracies at similar levels of ID logit drift, while the displayed points remain within the threshold.
   These trajectories show that substantial changes in target OOD performance remain accessible while approximately preserving the anchor's ID outputs.
    }
    \label{fig:id-mse-ood-accuracy}
\end{figure*}

Figure~\ref{fig:id-mse-ood-accuracy} tracks how target OOD accuracy changes alongside ID output drift during the search.
Across all displayed settings, the lower-loss and higher-loss branches lie above and below the anchor's OOD accuracy, respectively.
From step 5 to step 50, the separation generally widens as the searches reach more favorable and unfavorable OOD outcomes.
Throughout these changes, ID logit MSE remains within the $10^{-3}$ threshold at all displayed points.
In the CIFAR-10 setting, substantial OOD differences emerge while the two branches occupy similar ranges of ID logit MSE.
On Gaussian-S3, for example, ResNet-50 reaches approximately $79\%$ and $14\%$ OOD accuracy, while DenseNet-121 reaches approximately $77\%$ and $17\%$.
In the ImageNet-1K setting, the trajectories likewise separate under bounded ID output drift.
This progression is particularly clear for ViT-Small on ImageNet-Sketch: from step 5 to step 50, the lower-loss branch rises from approximately $36\%$ to $46\%$, while the higher-loss branch falls from approximately $30\%$ to $18\%$.
The increasing separation therefore persists across both dataset settings, even as the sampled weights remain within the ID preservation threshold.
Together, these results show that target-guided search can substantially improve or degrade OOD performance while maintaining approximate agreement with the anchor's ID outputs.

\begin{figure*}[t]
    \centering
    \includegraphics[width=1.0\linewidth]{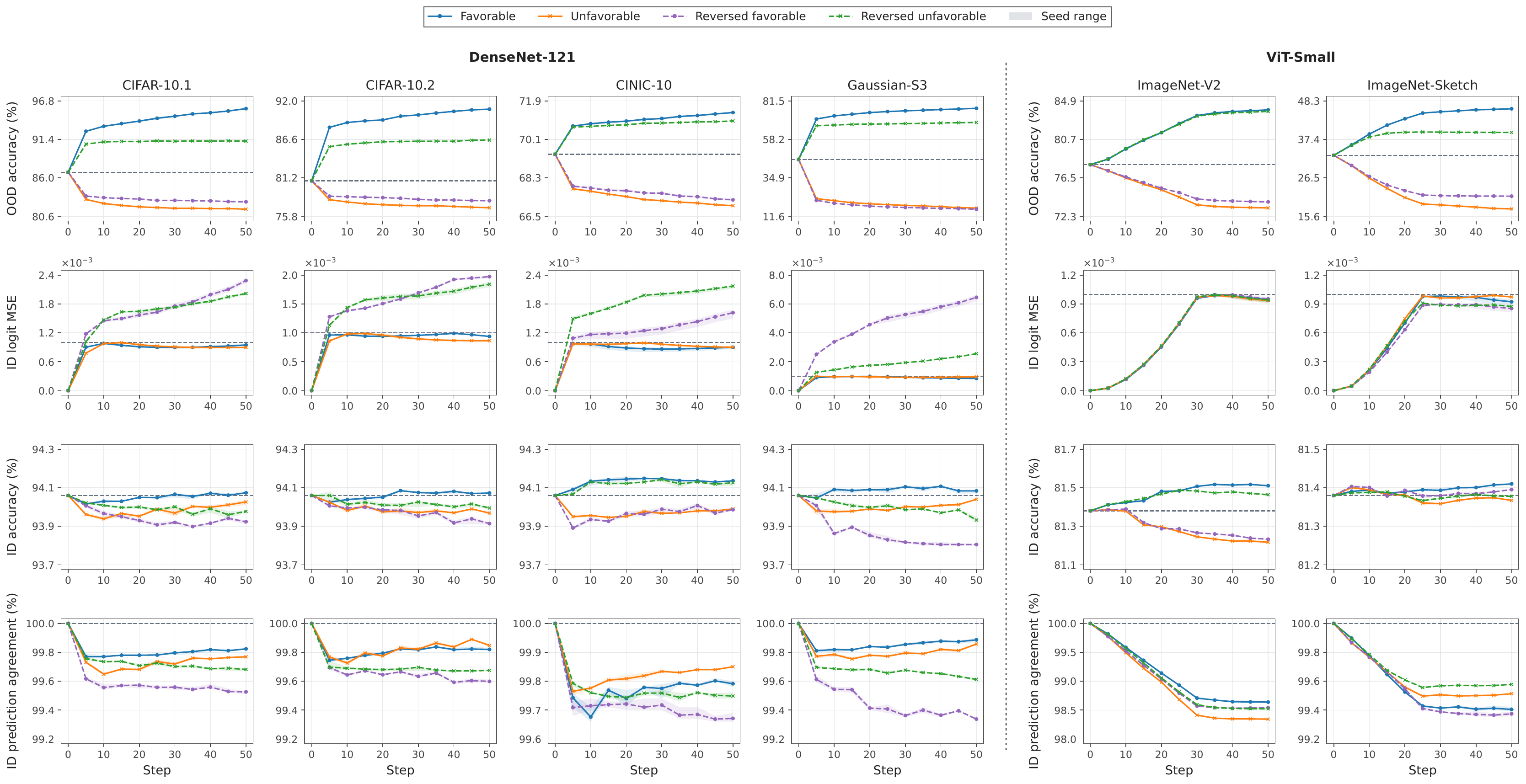} 
    \caption{
    \textbf{Effects of reversing weight displacements on OOD performance and ID preservation for additional architectures.}
    Panels show DenseNet-121 on the four CIFAR-10 OOD targets and ViT-Small on ImageNet-V2 and ImageNet-Sketch.
    We compare favorable and unfavorable search trajectories with their direction-reversed counterparts, obtained as $\boldsymbol{\theta}_{\mathrm{rev},t}=\boldsymbol{\theta}_0-\Delta\boldsymbol{\theta}_t$, where $\Delta\boldsymbol{\theta}_t=\boldsymbol{\theta}_t-\boldsymbol{\theta}_0$ is the anchor-relative displacement at step $t$.
    From top to bottom, the rows report OOD accuracy, ID logit MSE, ID accuracy, and ID prediction agreement with the anchor.
    Horizontal dashed lines mark the anchor baselines and the ID logit MSE threshold of $10^{-3}$.
    Shaded regions show the range across random seeds.
    Reversing unfavorable displacements improves OOD accuracy, whereas reversing favorable displacements degrades it.
    ID accuracy remains close to the anchor baseline and ID prediction agreement remains high overall, although some direction-reversed trajectories exceed the ID logit MSE threshold.
    }
    \label{fig:best-worst-reverse-densenet+vit}
\end{figure*}

\subsection{Reversing the Displacement}
\label{sec:supp-displacement-reversal}

Figure~\ref{fig:best-worst-reverse-densenet+vit} extends the displacement-reversal analysis to DenseNet-121 on CIFAR-10 and ViT-Small on ImageNet-1K.
For DenseNet-121, reversing unfavorable displacements raises OOD accuracy above the anchor baseline on all four targets, while reversing favorable displacements lowers it.
The reversed trajectories follow the same qualitative trend as searches in the opposite direction, although their attained accuracies differ.
For ViT-Small, reversing unfavorable displacements nearly recovers the favorable trajectory on ImageNet-V2.
On ImageNet-Sketch, the same reversal improves accuracy from the anchor's approximately $33\%$ to approximately $39\%$, compared with approximately $46\%$ along the favorable search trajectory.
Reversing favorable displacements reduces accuracy below the anchor baseline on both ImageNet targets.
Meanwhile, ID accuracy remains close to the anchor baseline and ID prediction agreement remains high overall.
Some reversed trajectories exceed the ID logit MSE threshold, particularly for DenseNet-121, so the reversal does not uniformly retain the original level of ID output preservation.
These results extend the reversal behavior observed for ResNet-50 to additional architectures and support a consistent relationship between displacement orientation and the direction of OOD performance change.

\begin{figure*}[t]
    \centering
    \includegraphics[width=1.0\linewidth]{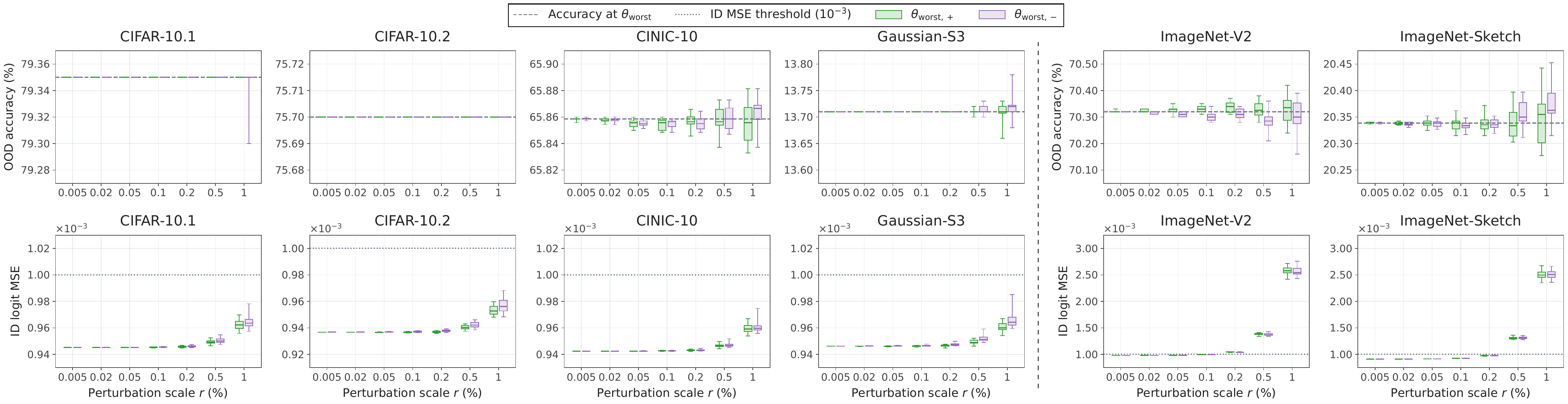}
    \caption{\textbf{Local stability around unfavorable weights.} For each ResNet-50 endpoint $\boldsymbol{\theta}_{\mathrm{worst}}$, we sample 16 random unit directions and apply paired perturbations $\pm\boldsymbol{\delta}$ of magnitude $r\|\boldsymbol{\theta}_0\|_2$. Panels cover the CIFAR-10 and ImageNet-1K settings. The top row reports target OOD accuracy; the bottom row reports ID logit MSE against the anchor. Dashed lines mark the unperturbed endpoint accuracies, and dotted lines mark the ID logit MSE threshold of $10^{-3}$. Green and purple boxplots summarize positive and negative perturbations, respectively. At smaller radii, the sampled perturbations retain the unfavorable target accuracy and approximate ID output agreement. At larger radii, target accuracy remains close to the endpoint reference, while ID logit MSE exceeds the threshold on the ImageNet targets.}
    \label{fig:worst-local-stability-resnet}
\end{figure*}

\begin{figure*}[t]
    \centering
    \includegraphics[width=1.0\linewidth]{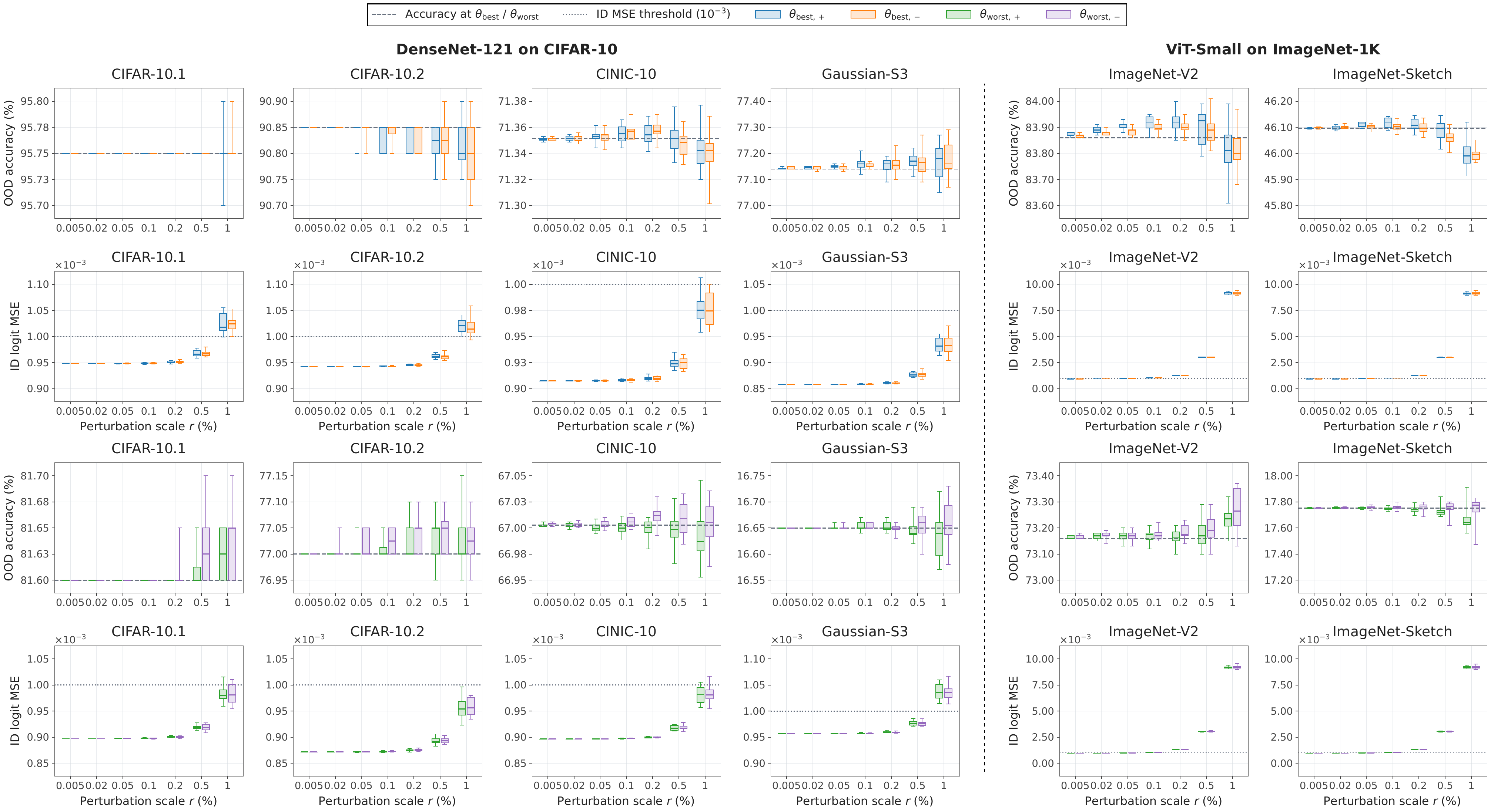}
    \caption{\textbf{Local stability around favorable and unfavorable weights for additional architectures.} Panels show DenseNet-121 on CIFAR-10 and ViT-Small on ImageNet-1K. For each selected endpoint, we sample 16 random unit directions and apply paired perturbations $\pm\boldsymbol{\delta}$ of magnitude $r\|\boldsymbol{\theta}_0\|_2$. The first two rows report target OOD accuracy and ID logit MSE around $\boldsymbol{\theta}_{\mathrm{best}}$; the last two rows report the same quantities around $\boldsymbol{\theta}_{\mathrm{worst}}$. Boxplots summarize the sampled perturbations, with colors distinguishing endpoints and perturbation signs. Dashed lines mark the unperturbed endpoint accuracies, and dotted lines mark the ID logit MSE threshold of $10^{-3}$. Both favorable and unfavorable OOD performance remain close to their endpoint references under small perturbations. At larger radii, accuracy variation generally increases and ID logit MSE can exceed the threshold, with a particularly pronounced increase for ViT-Small.}
    \label{fig:worst-best-local-stability-densenet+vit}
\end{figure*}

\begin{figure*}[t]
    \centering
    \includegraphics[width=1.0\linewidth]{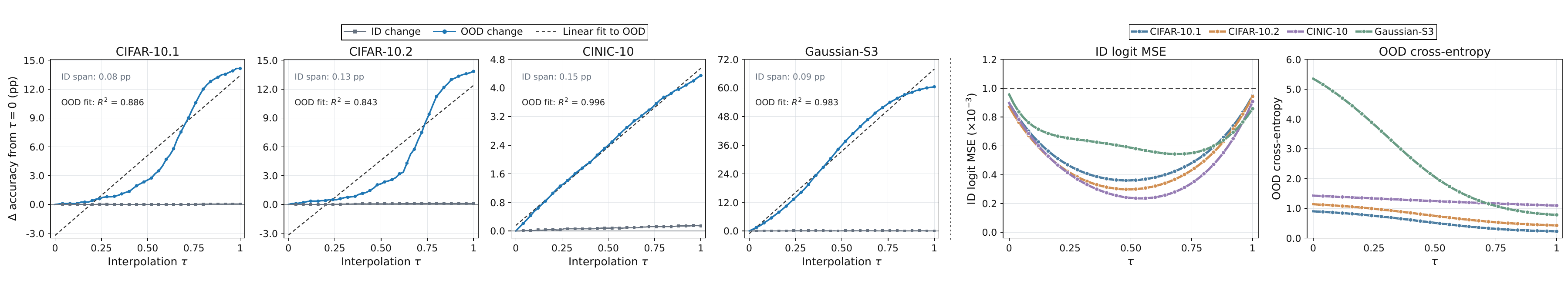}
    \caption{\textbf{OOD performance and ID output preservation along worst-to-best linear interpolation paths for DenseNet-121 on CIFAR-10.} 
    Weights are linearly interpolated as $\boldsymbol{\theta}(\tau)=(1-\tau)\boldsymbol{\theta}_{\mathrm{worst}}+\tau\boldsymbol{\theta}_{\mathrm{best}}$, with $\tau\in[0,1]$.
    The left four panels show changes in ID and target OOD accuracy relative to $\tau=0$.
    ID span denotes the difference between the maximum and minimum ID accuracies over the sampled interpolation points.
    Dashed lines show linear fits to the OOD accuracy changes as a function of $\tau$, with $R^2$ indicating the goodness of fit.
    The right two panels report ID logit MSE against the anchor and target OOD cross-entropy; the horizontal dashed line marks the ID logit MSE threshold of $10^{-3}$.
    Along these paths, OOD accuracy increases and target cross-entropy decreases, while ID accuracy varies by at most $0.15$ percentage points and ID logit MSE remains below the threshold at all sampled interpolation points.}
    \label{fig:worst-best-interpolate-densenet}
\end{figure*}

\begin{figure*}[t]
    \centering
    \includegraphics[width=0.7\linewidth]{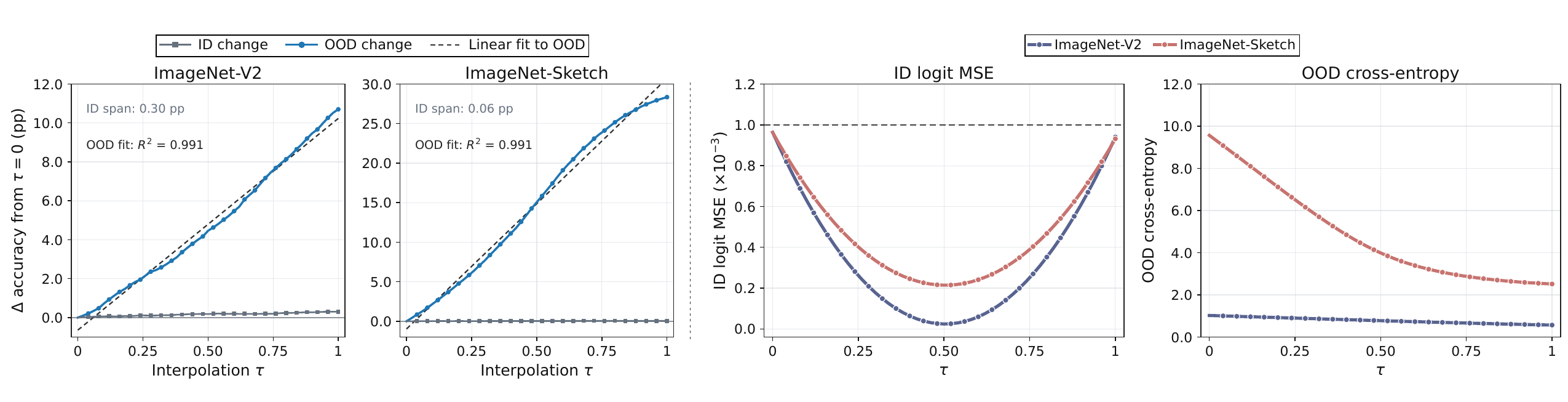}
    \caption{\textbf{OOD performance and ID output preservation along worst-to-best linear interpolation paths for ViT-Small on ImageNet-1K.}
    Weights are linearly interpolated as $\boldsymbol{\theta}(\tau)=(1-\tau)\boldsymbol{\theta}_{\mathrm{worst}}+\tau\boldsymbol{\theta}_{\mathrm{best}}$, with $\tau\in[0,1]$.
    The left two panels show changes in ID and target OOD accuracy relative to $\tau=0$ for ImageNet-V2 and ImageNet-Sketch.
    ID span denotes the difference between the maximum and minimum ID accuracies over the sampled interpolation points.
    Dashed lines show linear fits to the OOD accuracy changes as a function of $\tau$, with $R^2$ indicating the goodness of fit.
    The right two panels report ID logit MSE against the anchor and target OOD cross-entropy; the horizontal dashed line marks the ID logit MSE threshold of $10^{-3}$.
    For both target datasets, OOD accuracy increases approximately linearly and target cross-entropy decreases, while ID accuracy varies by at most $0.30$ percentage points.
    ID logit MSE first decreases and then increases, reaching a minimum near $\tau=0.5$ for each target while remaining below the threshold at all sampled interpolation points.
    }
    \label{fig:worst-best-interpolate-vit}
\end{figure*}

\begin{figure*}[t]
    \centering
    \includegraphics[width=1.0\linewidth]{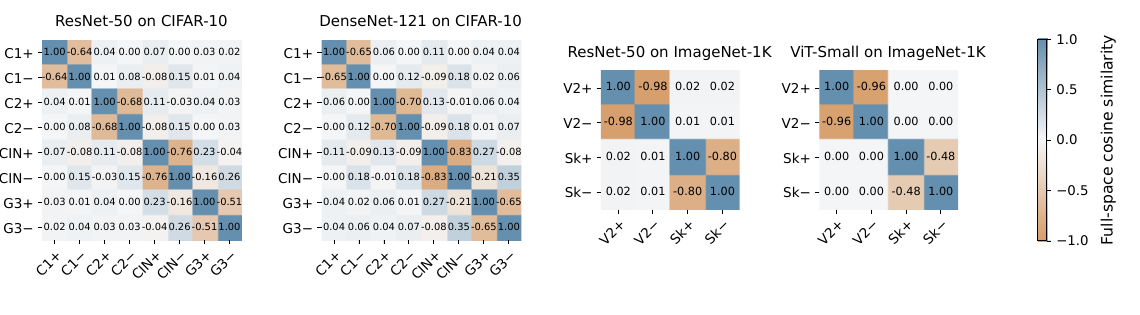}
    \caption{\textbf{Displacement similarities within and across OOD targets.} Cross-target entries report cosine similarities between unit-normalized, anchor-relative displacements in the full parameter space. Panels show ResNet-50 and DenseNet-121 on CIFAR-10, and ResNet-50 and ViT-Small on ImageNet-1K. C1, C2, CIN, G3, V2, and Sk denote CIFAR-10.1, CIFAR-10.2, CINIC-10, Gaussian-S3, ImageNet-V2, and ImageNet-Sketch, respectively. The suffixes $+$ and $-$ identify favorable and unfavorable displacements. Blue and orange indicate positive and negative similarities. The cross-target comparisons complement the projected geometry in Figure~\ref{fig:distribution-dependence}.}
    \label{fig:best-worst-direction-cosine}
\end{figure*}

\begin{figure*}[t]
    \centering
    \includegraphics[width=1.0\linewidth]{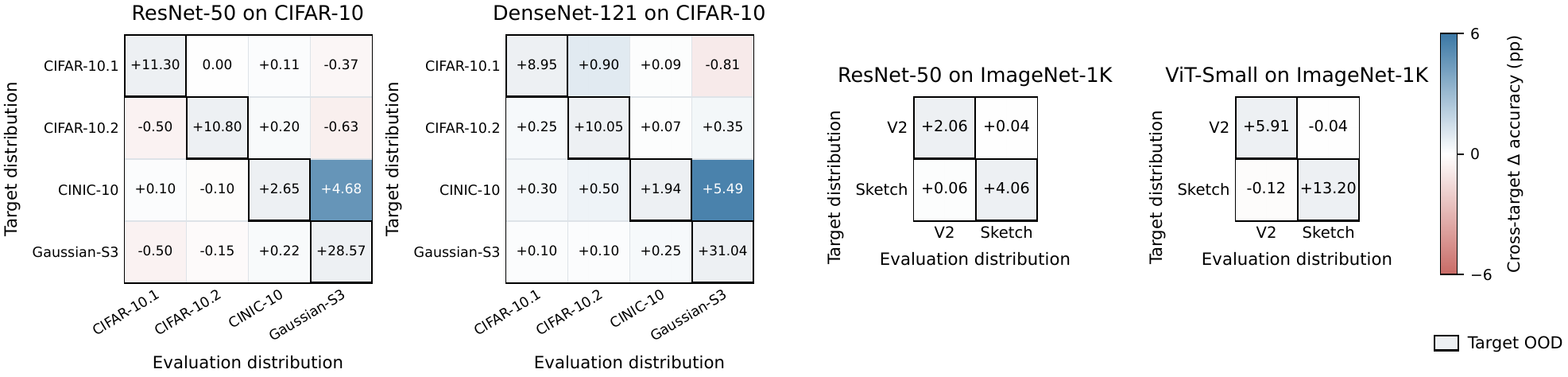}
    \caption{
    \textbf{Transfer of OOD accuracy gains across targets.}
    Rows identify the search target used to obtain $\boldsymbol{\theta}_{\mathrm{best}}$; columns identify the distribution on which the frozen weights are evaluated.
    Panels show ResNet-50 and DenseNet-121 on CIFAR-10, and ResNet-50 and ViT-Small on ImageNet-1K.
    Entries report accuracy changes from the same trained anchor, in percentage points.
    Boxed diagonal entries measure gains on the labeled search target, while off-diagonal entries measure transfer to other distributions without further optimization.
    Gains on the search target do not consistently transfer to other distributions, and transfer can be asymmetric.
    }
    \label{fig:cross-ood-target-all}
\end{figure*}

\begin{figure*}[ht]
    \centering
    \includegraphics[width=\linewidth]{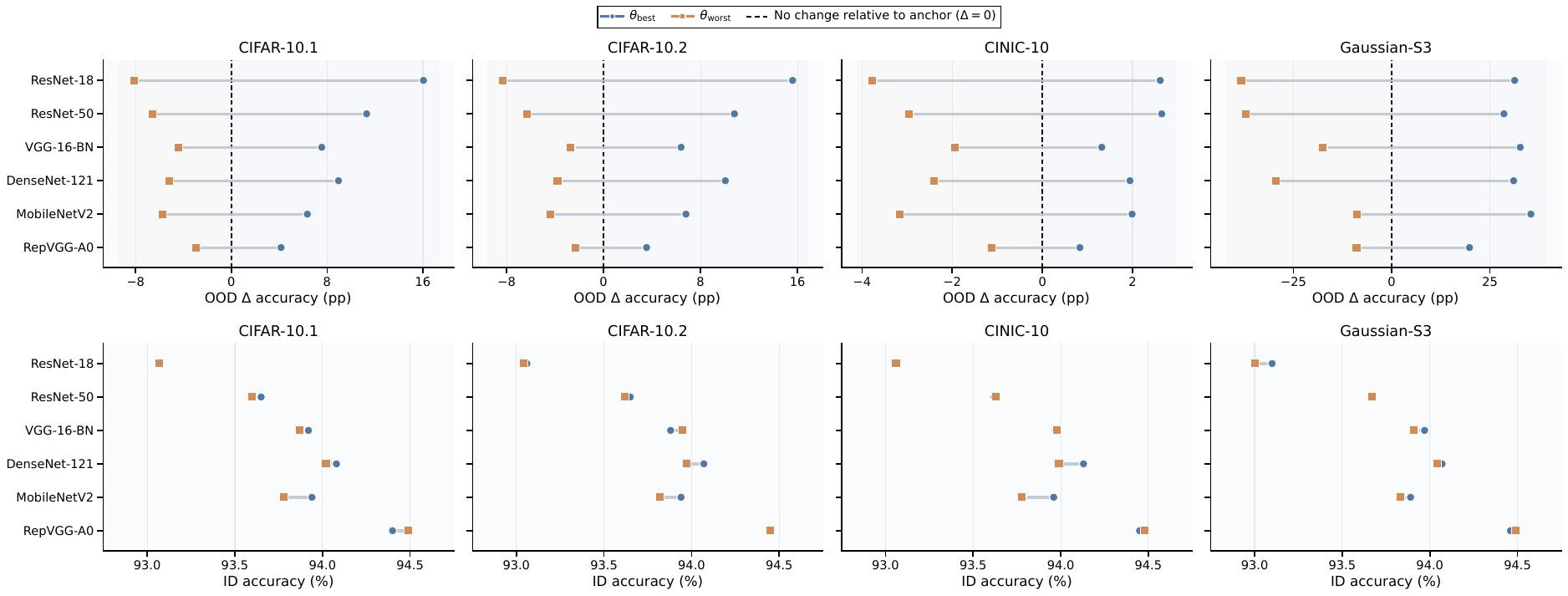}
    \caption{
    \textbf{ID and OOD accuracy across architectures.}
    Columns correspond to CIFAR-10.1, CIFAR-10.2, CINIC-10, and Gaussian-S3 in the CIFAR-10 setting.
    Each panel compares ResNet-18, ResNet-50, VGG-16-BN, DenseNet-121, MobileNetV2, and RepVGG-A0.
    Blue circles and orange squares denote the search endpoints
    $\boldsymbol{\theta}_{\mathrm{best}}$ and
    $\boldsymbol{\theta}_{\mathrm{worst}}$, respectively.
    Top panels show OOD accuracy changes relative to each architecture's trained anchor, measured in percentage points (pp); vertical dashed lines indicate no change.
    Bottom panels show the corresponding ID accuracies (\%).
    Gray segments connect the two endpoints for each architecture.
    Across all six architectures and four OOD targets, the endpoints exhibit higher and lower OOD accuracy than the anchor while maintaining closely matched ID accuracies.
    }
    \label{fig:architectures-id-ood-accuracy}
\end{figure*}

\begin{figure*}[ht]
    \centering
    \includegraphics[width=1.0\linewidth]{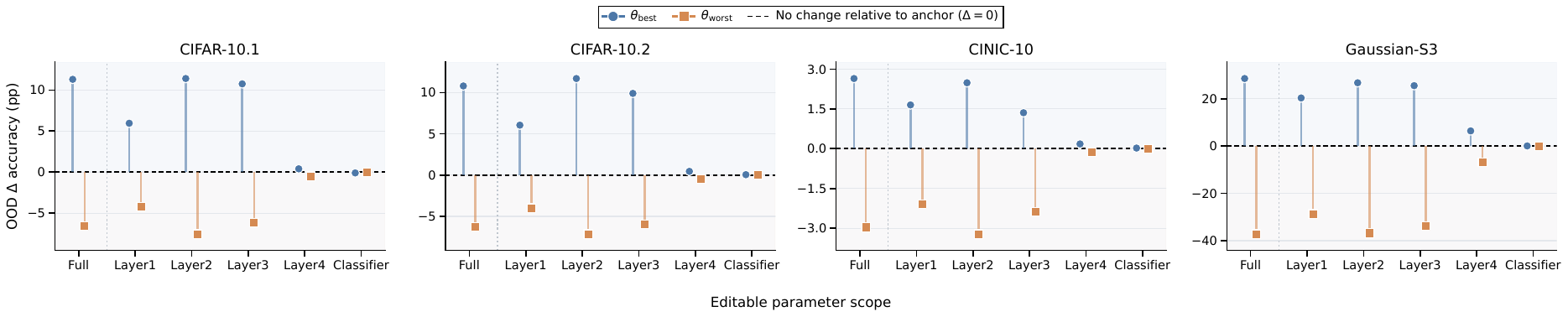}
    \caption{
    \textbf{OOD accuracy variation under different editable parameter scopes for ResNet-50.}
    Panels show results on CIFAR-10.1, CIFAR-10.2, CINIC-10, and Gaussian-S3 in the CIFAR-10 setting.
    Full allows all model parameters to change, while Layer1--Layer4 and Classifier restrict updates to the corresponding residual stage or classifier head.
    Blue circles and orange squares report OOD accuracy changes at $\boldsymbol{\theta}_{\mathrm{best}}$ and $\boldsymbol{\theta}_{\mathrm{worst}}$, respectively, relative to the trained anchor, in percentage points.
    Horizontal dashed lines mark no change from the anchor.
    Editing individual earlier stages retains substantial OOD variation, with Layer2 producing changes comparable to full-model editing on several targets.
    Restricting updates to Layer4 yields smaller changes, while editing only the classifier head leaves OOD accuracy nearly unchanged from the trained anchor at both favorable and unfavorable search endpoints across all four targets.
    Thus, substantial OOD variation remains possible without updating the entire model, but depends on the editable parameter scope.
    }
    \label{fig:resnet50-layer-ood-accuracy}
\end{figure*}

\subsection{Local Stability}
\label{sec:supp-local-stability}

We extend the local perturbation analysis to unfavorable ResNet-50 endpoints and to both favorable and unfavorable endpoints of DenseNet-121 and ViT-Small. 

Figure~\ref{fig:worst-local-stability-resnet} shows that the low OOD accuracy of ResNet-50's unfavorable endpoints persists under the sampled perturbations. In the CIFAR-10 setting, target accuracy changes little and ID logit MSE remains below $10^{-3}$ throughout the displayed radius range. On the ImageNet targets, target accuracy also remains close to the endpoint reference, although ID logit MSE increases to approximately $2.5\times10^{-3}$ at $r=1\%$.

Figure~\ref{fig:worst-best-local-stability-densenet+vit} shows similar persistence of favorable and unfavorable OOD performance for the additional architectures. At smaller radii, both endpoint types retain their target accuracy with limited ID logit drift. For example, at $r=0.2\%$ on Gaussian-S3, DenseNet-121 retains accuracies close to the favorable and unfavorable endpoint values of $77.14\%$ and $16.65\%$, respectively, while ID logit MSE remains below $10^{-3}$ around both endpoints. At larger radii, some DenseNet-121 configurations exceed the threshold, and ViT-Small reaches approximately $9\times10^{-3}$ at $r=1\%$ around both endpoint types. Nevertheless, target accuracies remain close to their respective endpoint references. Together, these results indicate that the observed OOD outcomes are not confined to single, precisely selected weight configurations. The separation between favorable and unfavorable OOD performance persists under small weight perturbations across these architectures, extending the endpoint observations to their sampled local neighborhoods.

\subsection{Worst-to-Best Linear Connectivity}
\label{sec:supp-linear-connectivity}

We extend the worst-to-best interpolation analysis to DenseNet-121 on CIFAR-10 and ViT-Small on ImageNet-1K.
Figures~\ref{fig:worst-best-interpolate-densenet} and~\ref{fig:worst-best-interpolate-vit} show that OOD accuracy increases and target cross-entropy decreases as the weights move from $\boldsymbol{\theta}_{\mathrm{worst}}$ to $\boldsymbol{\theta}_{\mathrm{best}}$.
For DenseNet-121, the accuracy changes are close to linear on CINIC-10 and Gaussian-S3, with $R^2$ values of $0.996$ and $0.983$, respectively.
For ViT-Small, both ImageNet-V2 and ImageNet-Sketch exhibit approximately linear accuracy increases, with $R^2=0.991$.
Meanwhile, ID accuracy varies by at most $0.15$ percentage points for DenseNet-121 and $0.30$ percentage points for ViT-Small.
Across all displayed paths, ID logit MSE remains below $10^{-3}$ at every sampled interpolation point and is generally lower in the interior than at the endpoints.
These results extend the linear connectivity observed for ResNet-50 to additional architectures.
Unfavorable and favorable OOD configurations are connected by straight paths in weight space, with approximate ID output preservation at the sampled intermediate weights.

\subsection{Displacement Directions Across Targets}

Figure~\ref{fig:best-worst-direction-cosine} complements the projected visualization in Figure~\ref{fig:distribution-dependence} by quantifying cross-target alignment in the full parameter space. Most cross-target similarities are close to zero. In particular, CIFAR-10.1 and CIFAR-10.2 have small full-space similarities despite their similar projected orientations, showing that proximity in the two-dimensional visualization does not necessarily imply alignment in the full parameter space. ImageNet-V2 and ImageNet-Sketch likewise have near-zero cross-target similarities for both architectures. CINIC-10 and Gaussian-S3 exhibit greater alignment: their favorable displacements have similarities of $0.23$ and $0.27$ for ResNet-50 and DenseNet-121, respectively, while their unfavorable displacements have similarities of $0.26$ and $0.35$. These comparisons further support the target-dependent structure of the explored weight changes.

\subsection{Distribution Dependence}

Figure~\ref{fig:cross-ood-target-all} shows that favorable weights found for one OOD target do not consistently improve performance on other distributions.
Across all four model--dataset settings, accuracy improves on the search target, while most off-diagonal changes remain small or negative.
A notable exception is transfer from CINIC-10 to Gaussian-S3: optimizing for CINIC-10 improves Gaussian-S3 accuracy by $4.68$ and $5.49$ percentage points (pp) for ResNet-50 and DenseNet-121, respectively.
The reverse transfer yields only $0.22$ and $0.25$ pp, indicating a consistent asymmetry across the two architectures.
In the ImageNet-1K setting, cross-target changes between ImageNet-V2 and ImageNet-Sketch are at most $0.12$ pp in absolute value, despite gains of up to $13.20$ pp on the search target.
These results suggest that the favorable changes found by target-guided search are largely distribution-specific, with selective transfer rather than uniform improvements across shifts.

\subsection{Architectures and Editable Parameter Scope}

Figure~\ref{fig:architectures-id-ood-accuracy} compares favorable and unfavorable search endpoints across six architectures in the CIFAR-10 setting.
For every architecture and target, the endpoints attain higher and lower OOD accuracy than the trained anchor while exhibiting closely matched ID accuracies.
The extent of OOD variation differs across architectures and targets: Gaussian-S3 shows the largest endpoint separation, whereas CINIC-10 shows the smallest.
RepVGG-A0 exhibits a narrower separation than the other architectures on every target.
Even for this architecture, however, closely matched ID accuracies coexist with clear differences in OOD performance.
These results show that OOD variation at similar ID accuracy extends beyond ResNet-50 and DenseNet-121, although its magnitude depends on the architecture.

Figure~\ref{fig:resnet50-layer-ood-accuracy} further examines whether this variation requires updating the entire model.
For ResNet-50, editing a single earlier residual stage still permits substantial changes in both directions.
Layer2 editing yields OOD accuracy gains of approximately $11$ percentage points on CIFAR-10.1 and CIFAR-10.2, comparable to full-model editing, and substantial increases and decreases on Gaussian-S3.
Layer1 and Layer3 also support OOD variation, with magnitudes that differ across targets.
In contrast, Layer4 produces much smaller changes on CIFAR-10.1, CIFAR-10.2, and CINIC-10, while editing only the classifier head yields negligible changes across all four targets.
Thus, substantial OOD variation is accessible through partial-model editing, but depends strongly on which parameters are editable.

\subsection{Consistency across Random Seeds}
\label{sec:supp-seed-consistency}

\begin{figure*}[ht]
    \centering
    \includegraphics[width=0.8\linewidth]{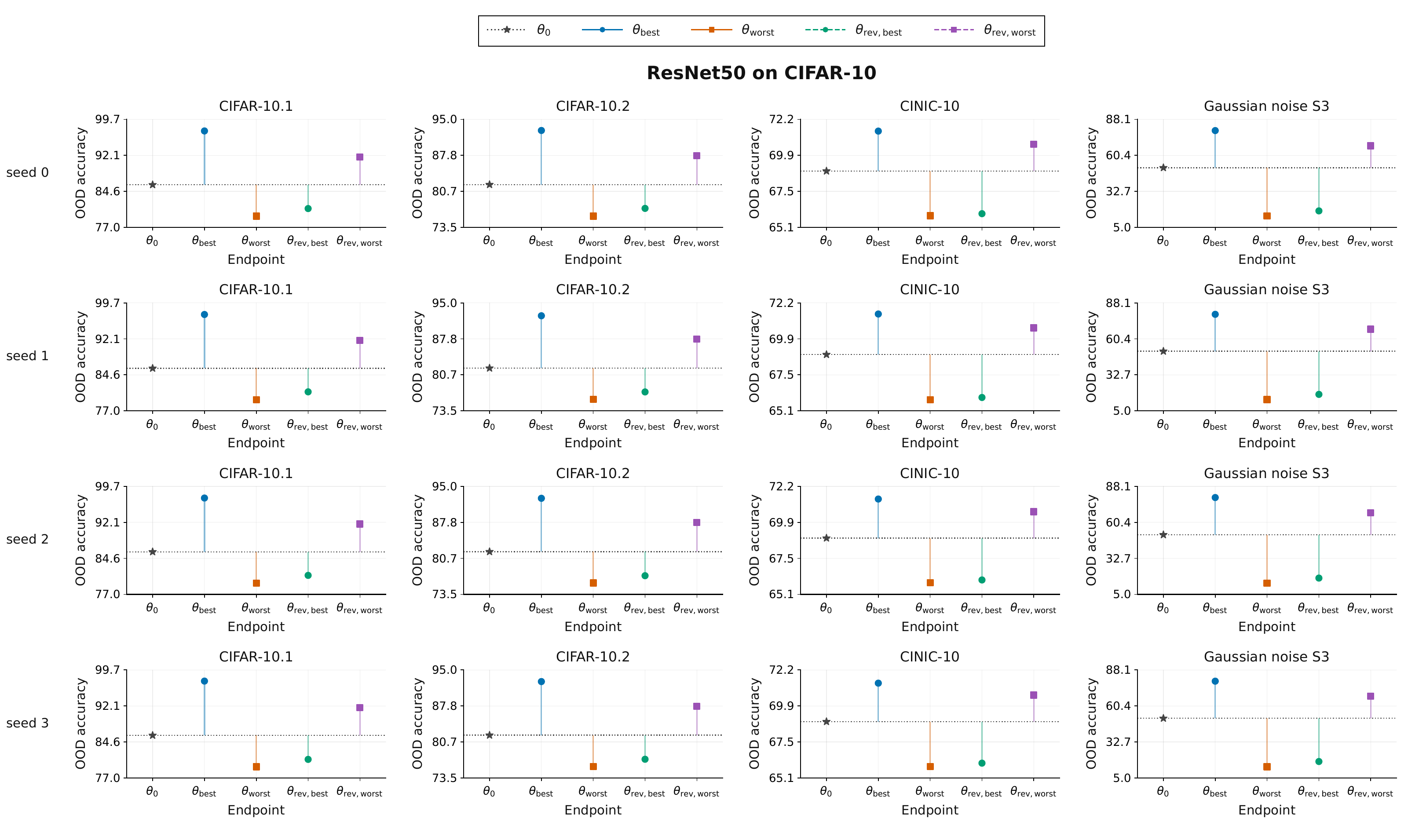}
    \caption{\textbf{OOD endpoint accuracy and displacement reversal across random seeds for ResNet-50 on CIFAR-10.} Rows correspond to seeds 0--3, and columns report OOD accuracy on CIFAR-10.1, CIFAR-10.2, CINIC-10, and Gaussian-S3. Each panel compares the anchor $\boldsymbol{\theta}_0$, the favorable and unfavorable endpoints $\boldsymbol{\theta}_{\mathrm{best}}$ and $\boldsymbol{\theta}_{\mathrm{worst}}$, and their reversed counterparts $\boldsymbol{\theta}_{\mathrm{rev,best}}$ and $\boldsymbol{\theta}_{\mathrm{rev,worst}}$. Reversed endpoints are obtained as $\boldsymbol{\theta}_{\mathrm{rev}}=\boldsymbol{\theta}_0-\Delta\boldsymbol{\theta}$, where $\Delta\boldsymbol{\theta}$ is the corresponding anchor-relative displacement. Horizontal dotted lines mark anchor accuracies, and vertical segments show deviations from these baselines. The separation between favorable and unfavorable outcomes and the effects of reversal remain consistent across the displayed seeds.}
    \label{fig:cifar10-resnet50-OOD-seed}
\end{figure*}

\begin{figure*}[ht]
    \centering
    \includegraphics[width=0.8\linewidth]{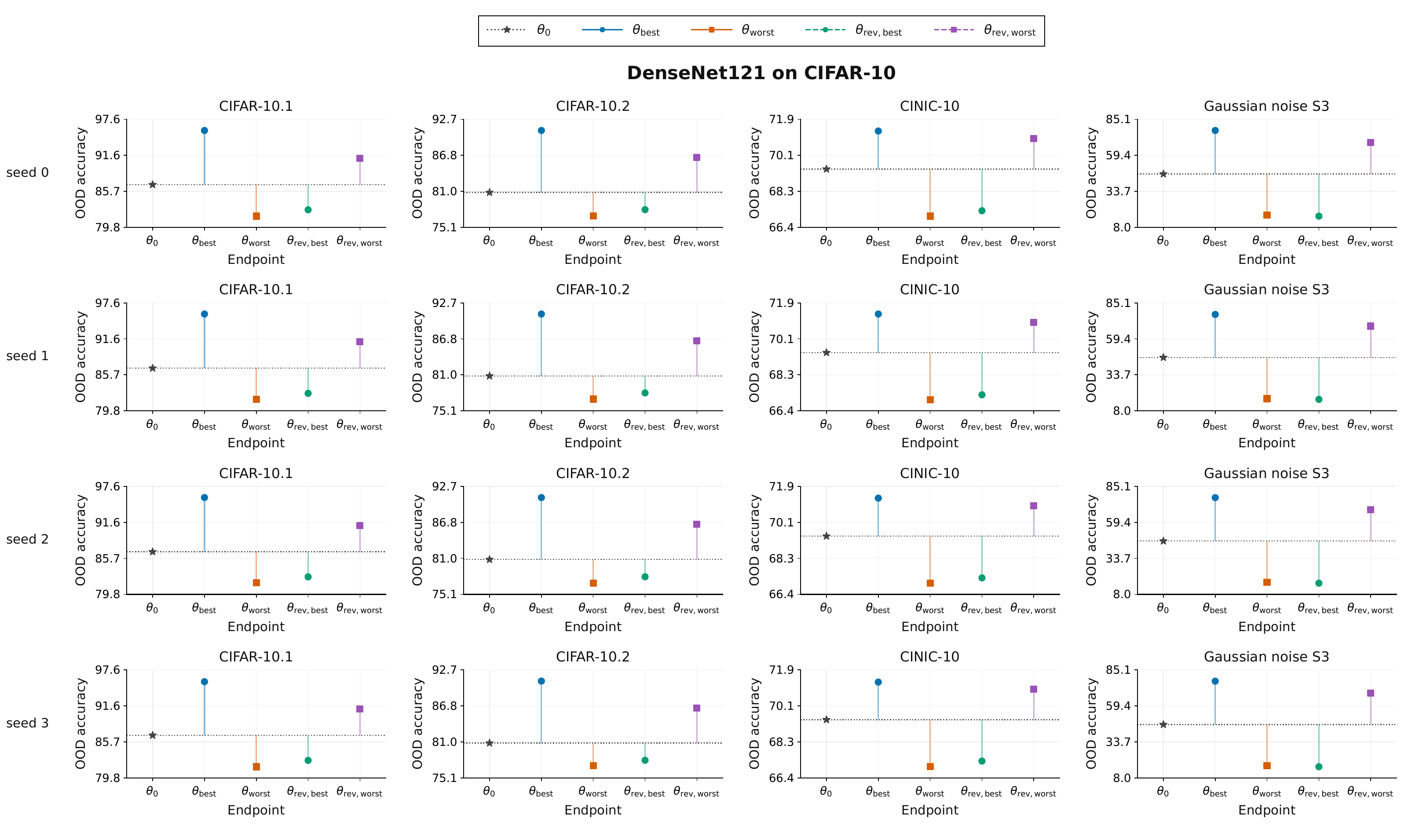}
    \caption{\textbf{OOD endpoint accuracy and displacement reversal across random seeds for DenseNet-121 on CIFAR-10.} Rows correspond to seeds 0--3, and columns report OOD accuracy on CIFAR-10.1, CIFAR-10.2, CINIC-10, and Gaussian-S3. Each panel compares the anchor $\boldsymbol{\theta}_0$, the favorable and unfavorable endpoints $\boldsymbol{\theta}_{\mathrm{best}}$ and $\boldsymbol{\theta}_{\mathrm{worst}}$, and their reversed counterparts $\boldsymbol{\theta}_{\mathrm{rev,best}}$ and $\boldsymbol{\theta}_{\mathrm{rev,worst}}$. Reversed endpoints are obtained as $\boldsymbol{\theta}_{\mathrm{rev}}=\boldsymbol{\theta}_0-\Delta\boldsymbol{\theta}$, where $\Delta\boldsymbol{\theta}$ is the corresponding anchor-relative displacement. Horizontal dotted lines mark anchor accuracies, and vertical segments show deviations from these baselines. Corresponding endpoints attain similar OOD accuracies across seeds and retain the same qualitative relationship to the anchor baseline.}
    \label{fig:cifar10-densenet121-OOD-seed}
\end{figure*}

\begin{figure*}[ht]
    \centering
    \includegraphics[width=0.8\linewidth]{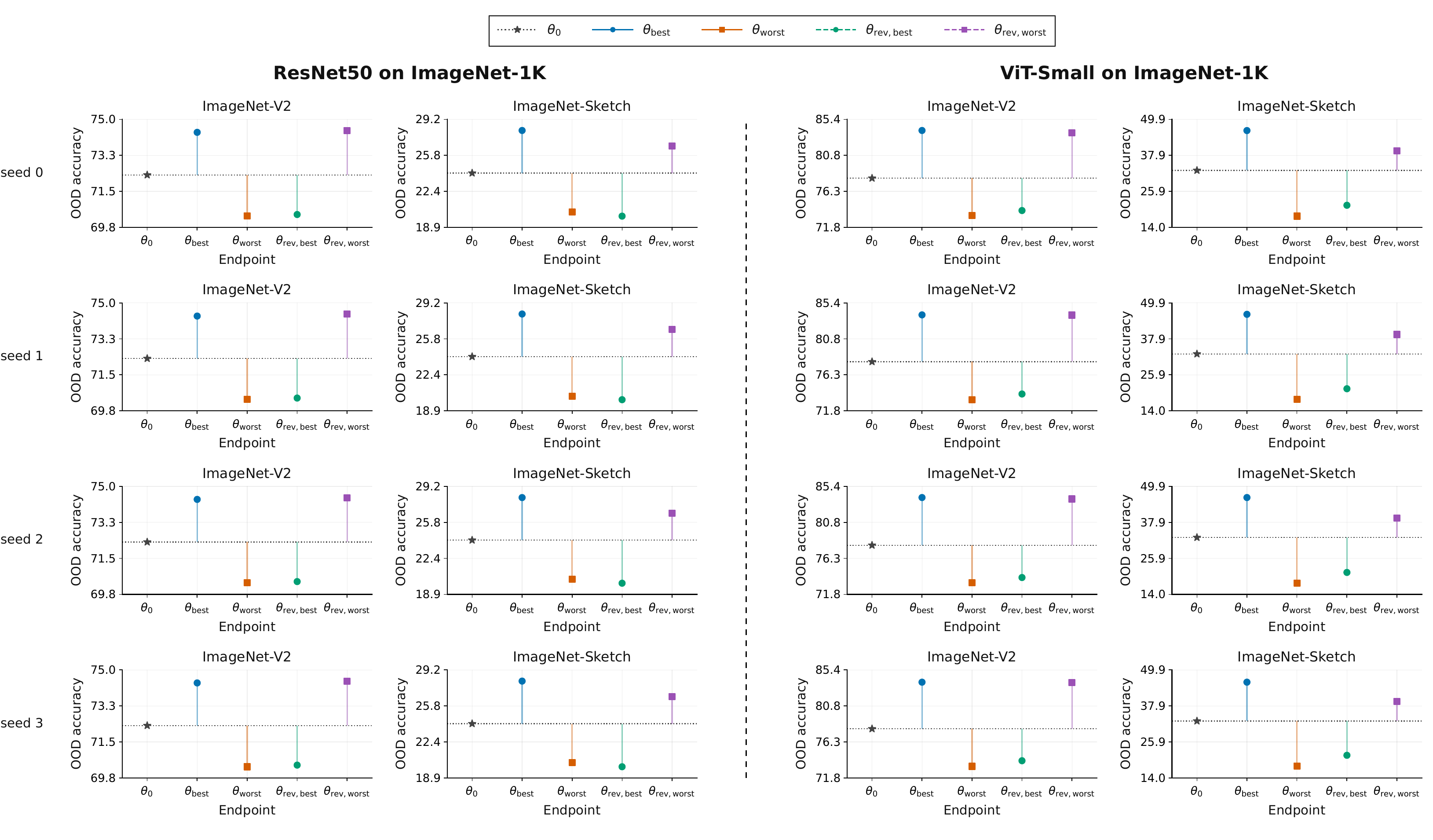}
    \caption{\textbf{OOD endpoint accuracy and displacement reversal across random seeds in the ImageNet-1K setting.} The left and right groups show ResNet-50 and ViT-Small, respectively, with rows corresponding to seeds 0--3. Within each group, columns report OOD accuracy on ImageNet-V2 and ImageNet-Sketch. Each panel compares the anchor $\boldsymbol{\theta}_0$, the favorable and unfavorable endpoints $\boldsymbol{\theta}_{\mathrm{best}}$ and $\boldsymbol{\theta}_{\mathrm{worst}}$, and their reversed counterparts $\boldsymbol{\theta}_{\mathrm{rev,best}}$ and $\boldsymbol{\theta}_{\mathrm{rev,worst}}$. Reversed endpoints are obtained as $\boldsymbol{\theta}_{\mathrm{rev}}=\boldsymbol{\theta}_0-\Delta\boldsymbol{\theta}$, where $\Delta\boldsymbol{\theta}$ is the corresponding anchor-relative displacement. Horizontal dotted lines mark anchor accuracies, and vertical segments show deviations from these baselines. Both architectures exhibit consistent endpoint accuracy patterns and reversal effects across the displayed seeds.}
    \label{fig:imagenet-resnet50+vit-OOD-seed}
\end{figure*}

Figures~\ref{fig:cifar10-resnet50-OOD-seed}, \ref{fig:cifar10-densenet121-OOD-seed}, and~\ref{fig:imagenet-resnet50+vit-OOD-seed} compare OOD endpoint accuracies across seeds 0--3. For each architecture and target, the corresponding endpoints attain similar accuracies across the displayed seeds, with differences that are small relative to the separation between favorable and unfavorable endpoints. In the CIFAR-10 setting, both ResNet-50 and DenseNet-121 consistently exhibit a large endpoint separation on Gaussian-S3 and a smaller separation on CINIC-10. In the ImageNet-1K setting, ResNet-50 and ViT-Small likewise retain similar endpoint accuracy patterns across seeds on both ImageNet-V2 and ImageNet-Sketch. The reversed endpoints also maintain the same qualitative relationship to the anchor baseline across the displayed runs.

\begin{figure*}[ht]
    \centering
    \includegraphics[width=0.8\linewidth]{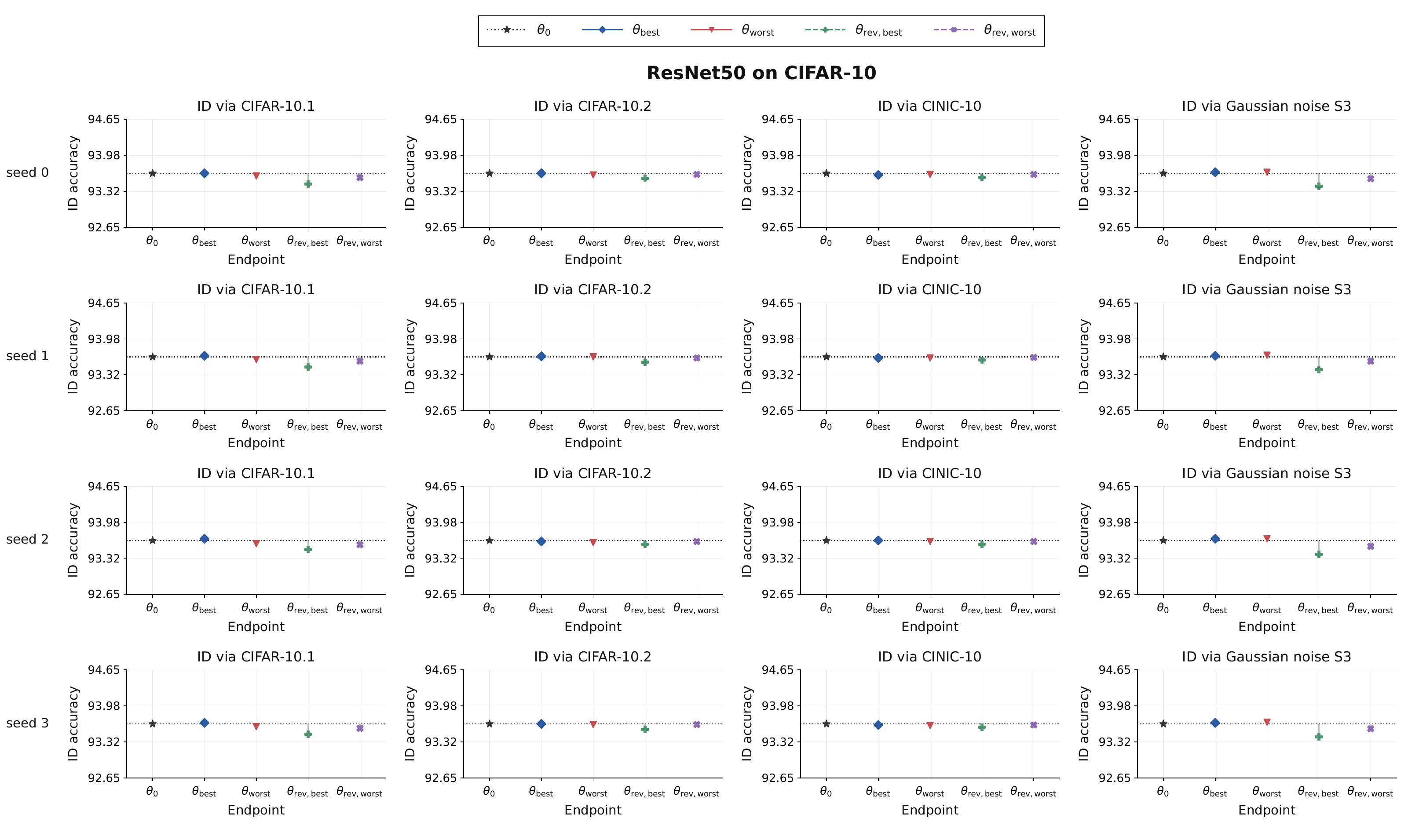}
    \caption{\textbf{ID accuracy of target-specific endpoints across random seeds for ResNet-50 on CIFAR-10.} Rows correspond to seeds 0--3, and columns identify the OOD search targets used to obtain the weights: CIFAR-10.1, CIFAR-10.2, CINIC-10, and Gaussian-S3. All panels report accuracy on the CIFAR-10 test set. Each panel compares the anchor, favorable and unfavorable endpoints, and their reversed counterparts, matching the model--target--seed configuration in Figure~\ref{fig:cifar10-resnet50-OOD-seed}. Horizontal dotted lines mark anchor accuracy, and vertical segments show endpoint deviations. ID accuracy remains close to the anchor baseline across the displayed targets and seeds.}
    \label{fig:cifar10-resnet50-ID-seed}
\end{figure*}

\begin{figure*}[ht]
    \centering
    \includegraphics[width=0.8\linewidth]{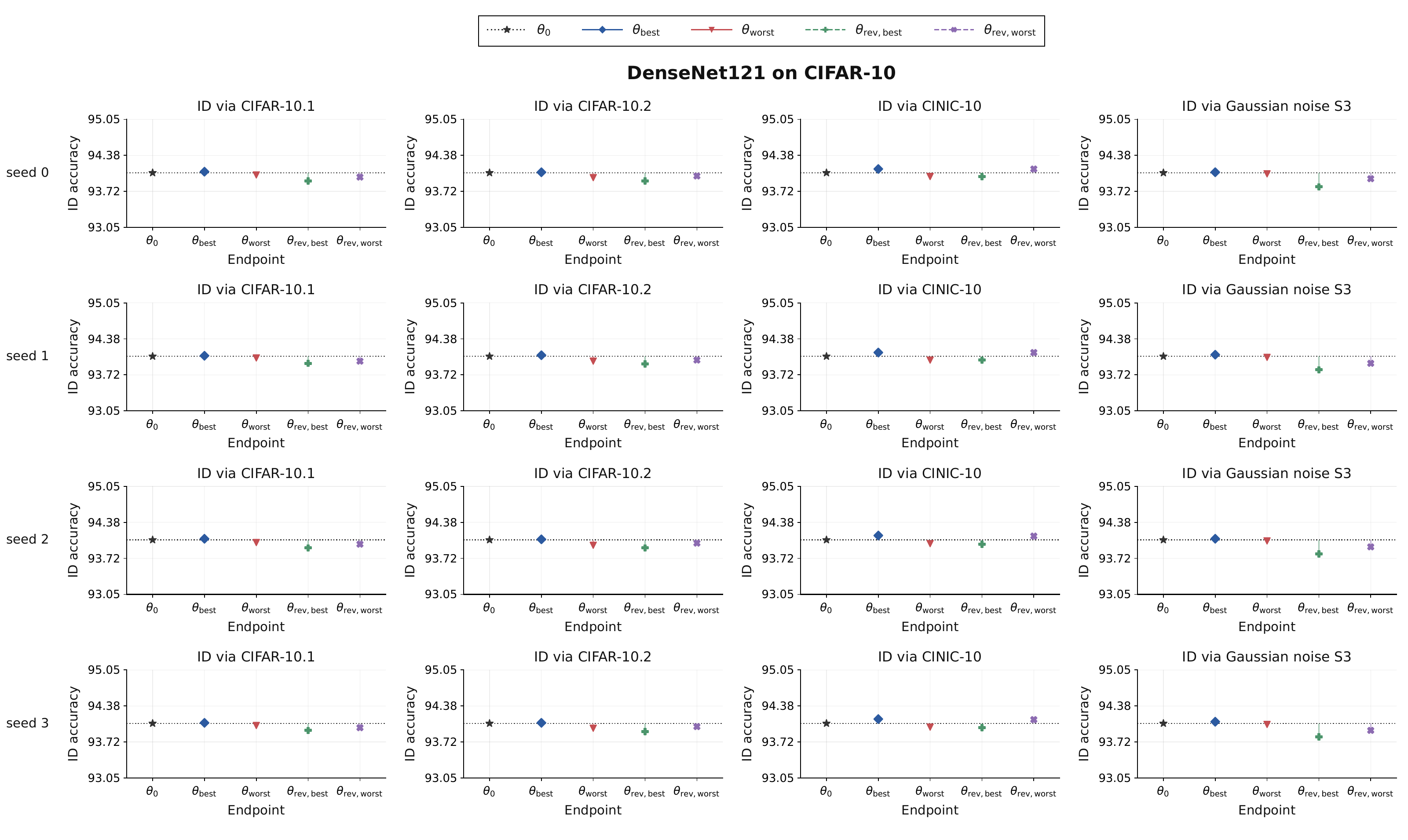}
    \caption{\textbf{ID accuracy of target-specific endpoints across random seeds for DenseNet-121 on CIFAR-10.} Rows correspond to seeds 0--3, and columns identify the OOD search targets used to obtain the weights: CIFAR-10.1, CIFAR-10.2, CINIC-10, and Gaussian-S3. All panels report accuracy on the CIFAR-10 test set. Each panel compares the anchor, favorable and unfavorable endpoints, and their reversed counterparts, matching the model--target--seed configuration in Figure~\ref{fig:cifar10-densenet121-OOD-seed}. Horizontal dotted lines mark anchor accuracy, and vertical segments show endpoint deviations. The small changes in ID accuracy recur across the displayed seeds for each search target.}
    \label{fig:cifar10-densenet121-ID-seed}
\end{figure*}

\begin{figure*}[ht]
    \centering
    \includegraphics[width=0.8\linewidth]{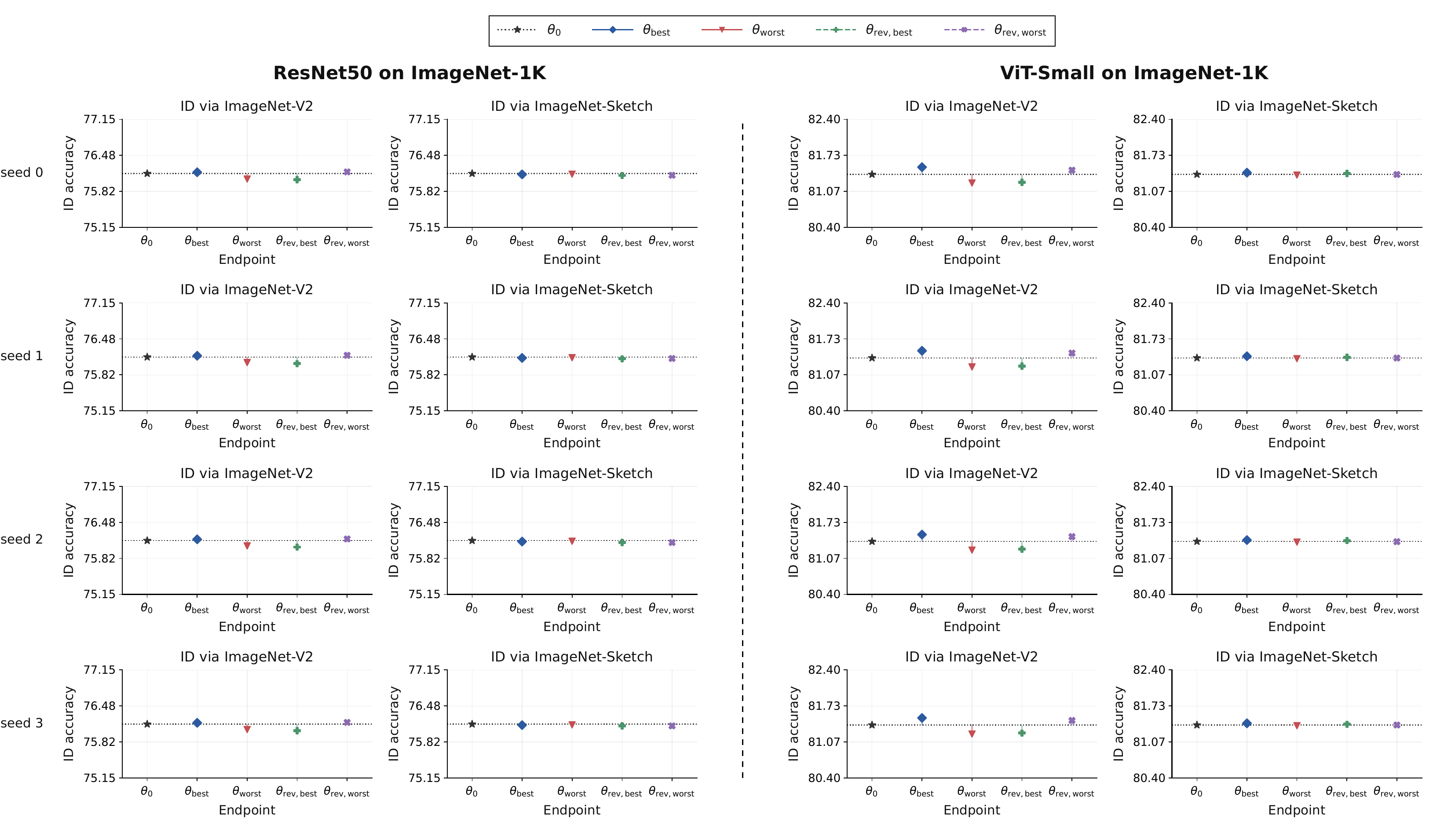}
    \caption{\textbf{ID accuracy of target-specific endpoints across random seeds in the ImageNet-1K setting.} The left and right groups show ResNet-50 and ViT-Small, respectively, with rows corresponding to seeds 0--3. Within each group, columns identify ImageNet-V2 and ImageNet-Sketch as the OOD search targets used to obtain the weights. All panels report accuracy on the ImageNet-1K validation set. Each panel compares the anchor, favorable and unfavorable endpoints, and their reversed counterparts, matching the model--target--seed configuration in Figure~\ref{fig:imagenet-resnet50+vit-OOD-seed}. Horizontal dotted lines mark anchor accuracy, and vertical segments show endpoint deviations. ID accuracy remains close to the respective anchor baseline across both architectures, targets, and the displayed seeds.}
    \label{fig:imagenet-resnet50+vit-ID-seed}
\end{figure*}

Figures~\ref{fig:cifar10-resnet50-ID-seed}, \ref{fig:cifar10-densenet121-ID-seed}, and~\ref{fig:imagenet-resnet50+vit-ID-seed} report ID accuracy for weights obtained from searches with different random seeds, with results presented separately for each OOD target.
Within each model--target configuration, the original and reversed endpoints produce similar ID accuracies and show only small deviations from the corresponding trained anchor.
These results show that the observed OOD separation and reversal behavior recur across repeated searches from each fixed anchor, alongside consistently small changes in ID accuracy.

\section{Discussion and Future Work}
\label{sec:supp_discussion}

Our results show that substantial OOD performance variation remains accessible near trained weights while approximately preserving ID outputs.
The directional structure, local stability, and interpolation results reveal regularities in this variation.
The discovered performance ranges, however, reflect the outcomes of the specified search procedure and budget, rather than global extrema.
Moreover, the searches rely on target labels to guide changes in OOD performance.
An important direction for future work is to identify favorable directions without relying on target labels.
For example, future studies could explore whether GPT6 Astra-assisted direct weight editing~\cite{takehi2026weightspace} can improve OOD performance while approximately preserving ID outputs, without using target labels to guide the edits.
Another direction is to characterize the conditions under which improvements on one distribution transfer to others.

